\documentclass[10pt,twocolumn,letterpaper]{article}

\usepackage[pagenumbers]{cvpr} 

\usepackage{booktabs}  
\usepackage{colortbl}  
\usepackage{placeins}  
\usepackage{xspace}
\usepackage{algorithm}  
\usepackage[noend]{algpseudocode}
\newcommand{\method}{TerriFi\xspace}  

\usepackage{fontawesome5}
\newcommand{\dslot}[1]{\makebox[0.9em][c]{\scriptsize#1}}
\definecolor{datasat}{HTML}{1C7ED6}    
\definecolor{dataphoto}{HTML}{E8590C}  
\definecolor{dataclim}{HTML}{2F9E44}   
\definecolor{databird}{HTML}{7048E8}   
\newcommand{\dsat}{\dslot{\textcolor{datasat}{\faSatellite}}}
\newcommand{\dphoto}{\dslot{\textcolor{dataphoto}{\faCamera}}}
\newcommand{\dclim}{\dslot{\textcolor{dataclim}{\faThermometerHalf}}}
\newcommand{\dbird}{\dslot{\textcolor{databird}{\faDove}}}
\newcommand{\dnone}{\dslot{}}
\newcommand{\datakey}{Data: \textcolor{datasat}{\faSatellite}~satellite imagery, \textcolor{dataphoto}{\faCamera}~ground-level photos, \textcolor{dataclim}{\faThermometerHalf}~climate, \textcolor{databird}{\faDove}~species observations.}

\makeatletter
\g@addto@macro\normalsize{%
  \setlength\abovedisplayskip{5pt plus 2pt minus 2pt}%
  \setlength\belowdisplayskip{5pt plus 2pt minus 2pt}%
  \setlength\abovedisplayshortskip{2pt plus 1pt}%
  \setlength\belowdisplayshortskip{3pt plus 1pt minus 1pt}}
\makeatother

\newcommand{\comment}[1]{}

\definecolor{cvprblue}{rgb}{0.21,0.49,0.74}
\usepackage[pagebackref,breaklinks,colorlinks,allcolors=cvprblue]{hyperref}

\def\confName{CVPR}
\def\confYear{2027}

\title{\method: Territory Fields of the Earth}

\author{Maan Qraitem$^{1}$ \quad Brian Wei$^{1}$ \quad Daniel Cher$^{1}$ \quad Eric Xing$^{1}$ \quad Isaac Corley$^{2}$ \quad Nathan Jacobs$^{1}$\\
$^{1}$Washington University in St.\ Louis \qquad $^{2}$Taylor Geospatial\\
{\tt\small \{maan, b.j.wei, cher, e.xing, jacobsn\}@wustl.edu \quad isaac.corley@taylorgeospatial.org}\\[4pt]
{\small \url{https://mvrl.github.io/Terrifi/}}
}

\begin{document}
\maketitle
\setcounter{topnumber}{99}  
\begin{abstract}

Location encoders map geographic coordinates to representations summarizing local semantic information. However, most use a single network to represent a huge, constantly changing Earth. Fitting this into one model is difficult, and updating it as new data arrives is costly. Moreover, these models represent the Earth through scale-ambiguous points, whereas people understand geography through various \textit{regions}, from cities to biomes. 
Building on this intuition, we propose \method, which partitions the Earth into semantically coherent territories that can be fitted and updated independently, mirroring how geospatial data is natively stored.
Each territory is represented by a compact local code that a shared decoder maps to a full embedding. This structure enables efficient, localized updates, as fitting to new imagery only requires updating the territories the new data covers, while additional modalities can be incorporated as independent layers. \method also natively represents the Earth as a collection of regions instead of scale-ambiguous points, giving a native way to answer region and polygon queries: any area is a composition of the lightweight territories it overlaps with no expensive point sampling.
Despite being one-third the size of the strongest published location encoder, \method outperforms it on point and regional benchmarks. Compared with an implicit encoder trained on the same data, \method is more accurate and 
faster, while supporting local updates and additional modalities without degrading performance.

\end{abstract}
    
\section{Introduction}
\label{sec:intro}

\begin{figure}[t]
  \centering
  \includegraphics[width=0.95\linewidth]{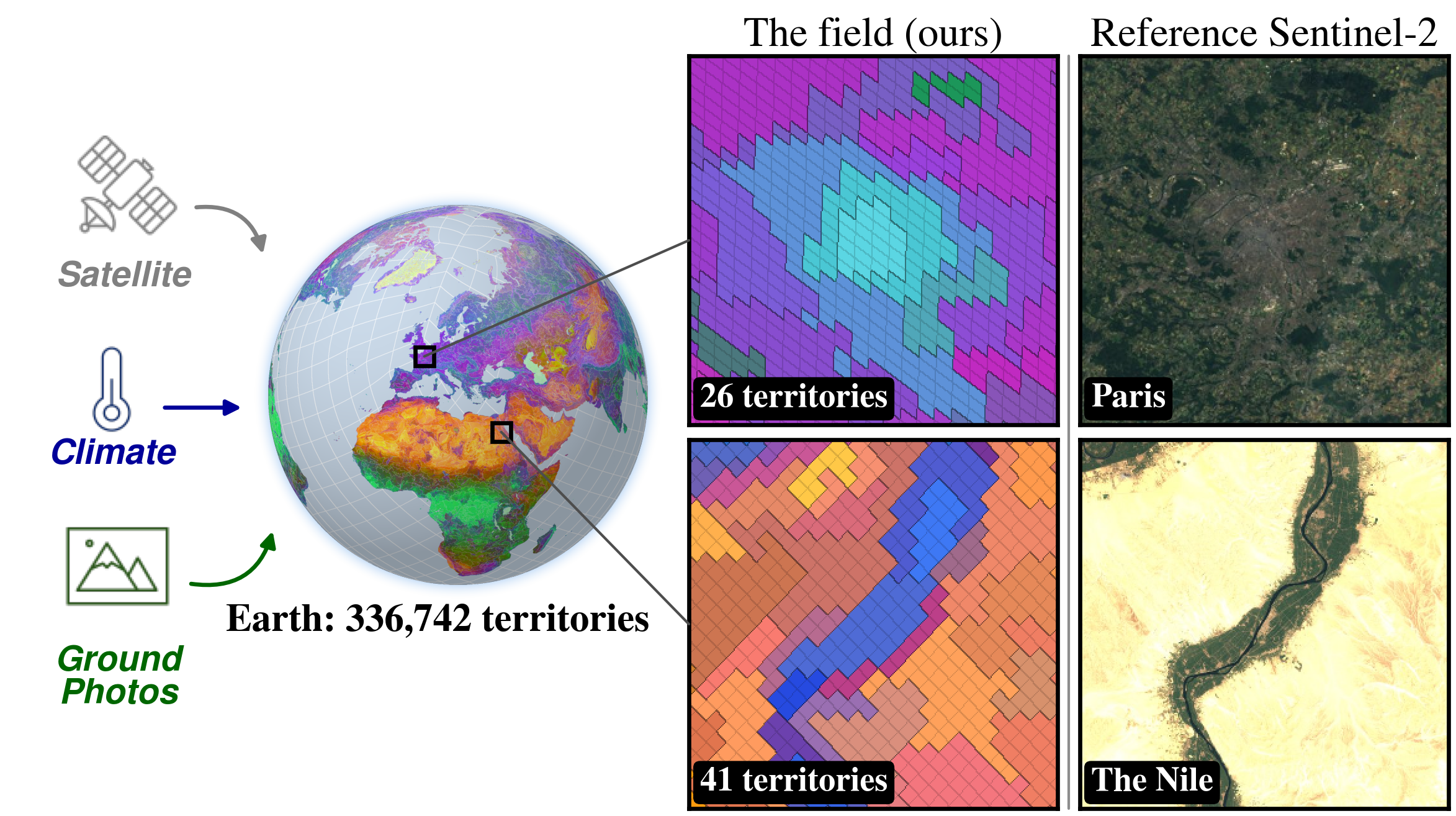}
  \caption{\textbf{\method combines multimodal information on top of territories.} Each territory holds one short code. 336,742 territories cover the whole Earth. Territories follow where the land varies: Paris and the narrow valley of the Nile stand apart from the farmland and desert around them. Colors show each territory's embedding; right, the same places in Sentinel-2.}
  \label{fig:teaser}
  \vspace{-4mm}
\end{figure}

\begin{figure*}[t]
  \centering
  \includegraphics[width=0.95\textwidth]{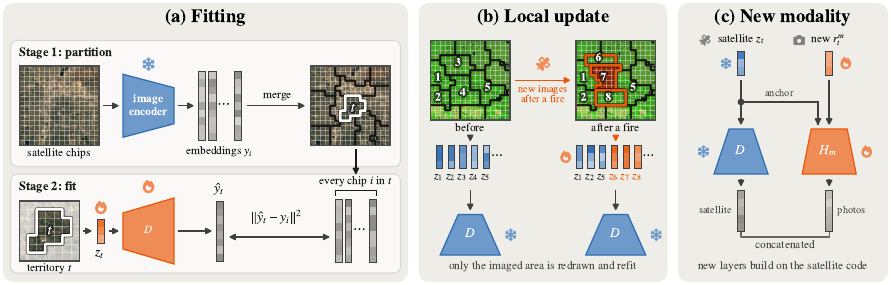}
  \caption{\textbf{\method workflow.} (a) Fitting, which first sets up territories by merging neighboring cells and then learns a compact code for each that the decoder turns into the image encoder's embeddings. (b) Local update, where \method redraws the territories that new images cover, here a burn scar's, and refits their codes, while every other territory and the decoder stay unchanged. (c) Modular design, in which residual layers of new modalities are added on demand.}
  \label{fig:schematic}
  \vspace{-4mm}
\end{figure*}

Many questions about the Earth are now answered from learned embeddings: ecologists map where species live~\cite{sinr2023}, and economists and public-health researchers estimate income and health where surveys are sparse~\cite{mosaiks2021,pdfm2024}. These questions span spatial scales, from neighborhoods to countries, and domains like identifying watersheds~\cite{hydrobasins2013} or burn scars~\cite{mtbs2007}. 
Location encoders, which map a location to an embedding summarizing what is known about it, are an attractive lightweight way to answer them; they are trained on satellite or ground imagery~\cite{satclip2025,tte2026,geoclip2023,csp2023}, environmental data~\cite{sinr2023,climplicit2025}, or several encoders~\cite{mind2026,sled2026}. As labels are often sparse, recent work focuses on generalizing to places without labels in downstream training and on tasks that need high resolution, such as predicting nighttime lights~\cite{mind2026}.

\begin{figure*}[t]
  \centering
  \includegraphics[width=\textwidth]{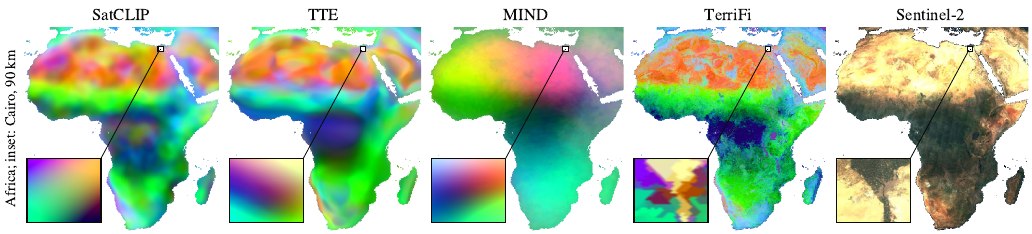}
  \caption{\textbf{High-resolution representations.} Unlike SatCLIP, TTE, and MIND, which are smooth implicit location encoders, \method is a dense hybrid location encoder, so it resolves the Nile and its fields around Cairo (inset, 90\,km), as Sentinel-2 shows. It still generalizes better to unseen regions (Table~\ref{tab:coordbench}) at a third of MIND's size. Colors: each model's top three principal components.}
  \label{fig:representations}
  \vspace{-6mm}
\end{figure*}

Yet location encoders remain smooth (Figure~\ref{fig:representations}), so they resolve fine detail poorly, especially far from where they were sampled. This is because they fold sparse samples of the Earth into a single network, which is slow to fit fine detail~\cite{spectralbias2019,fourierfeatures2020,siren2020}. That network must also be retrained as a whole to take in new data, and it describes the Earth only through points, whose scale is ambiguous, whereas many questions such as population density concern regions.

To mitigate these issues, we propose \method, a lightweight and modular location encoder that enables flexible querying of a dynamic Earth (Figure~\ref{fig:teaser}). \method partitions the sphere into a collection of semantically coherent territories, each assigned a compact code fit to all the satellite imagery that covers it, so that it learns a dense, high-resolution representation rather than a smooth one (Figure~\ref{fig:representations}). A shared global decoder then maps the codes to an embedding aligned with geospatial modalities. Given that territories are semantically coherent, their single codes distill many consistent images rather than averaging dissimilar ones, which makes them both easier to learn and cheaper to store. This hybrid design is lightweight and enables several modular capabilities.

\noindent\textbf{Local updates.} As new data arrives for a region of interest, such as after a wildfire or a new season of imagery, territories can be locally refitted without disrupting other representations on the globe (Figure~\ref{fig:schematic}b). 

\noindent\textbf{New modalities.} New modalities are added as independent layers over the same territories, leaving earlier layers and their probes untouched (Figure~\ref{fig:schematic}c).

\noindent\textbf{Regional queries.} Because cells have equal area and known territories, the embedding of any region can be computed as an exact sum over the territories it covers, so the extent of a query is a choice of the user, from a single cell to a country. To evaluate location encoders over regions, we introduce US-PolyBench, a benchmark of seven regional location tasks over U.S. ZIP codes and counties.

\noindent\textbf{Adaptive integration.} Regional queries often concern only part of the region, such as its towns when predicting income (Figure~\ref{fig:farmland}). \method groups its territory codes into a few land types, such as cities and farmland, and learns for each task how much each type counts in the regional average.

We evaluate \method on 52 point benchmarks~\cite{mind2026} and seven regional tasks. At a third of the size of the strongest published location encoder, MIND+CP~\cite{mind2026}, \method outperforms it on both, with its margin widest in regions held out from downstream training. Against an implicit location encoder trained on the same data at the same size, \method is more accurate, takes in new imagery and new modalities while everything else stays unchanged, and is far faster to train and query.

\noindent Our contributions are as follows:
\begin{enumerate}
\item We propose \method, a lightweight hybrid location encoder that partitions the Earth into semantically coherent territories decoded by a small shared network.
\item We show that this structure natively supports local updates, modular modality layers, exact regional queries, and task-adaptive integration.
\item We introduce US-PolyBench\footnote{\url{https://github.com/mvrl/US-PolyBench}}, a benchmark of seven regional location tasks over U.S. ZIP codes and counties.
\item We show \method outperforms the strongest published location encoder on point and regional benchmarks, and compared with an implicit location encoder trained on identical data, achieves higher accuracy, faster queries, and better stability under updates and new modalities.
\end{enumerate}

\section{Related Work}
\label{sec:related}


\paragraph{Implicit Location Encoders.}
Implicit location encoders represent the Earth with a single network that maps a coordinate to geospatial features for downstream tasks~\cite{locationencodingreview2022}. Prior work explores positional bases such as multi-scale sinusoids~\cite{space2vec2020,sphere2vec2023}, random Fourier features~\cite{geoclip2023}, and spherical harmonics~\cite{sphericalharmonics2024}. Most approaches train contrastively~\cite{clip2021} against colocated satellite imagery~\cite{satclip2025}, ground-level photos~\cite{geoclip2023,csp2023,g3_2024}, or multiple sources~\cite{taxabind2025,gair2026,unigeoclip2026}, while others regress modalities directly~\cite{climplicit2025,sinr2023}. Recent work instead distills frozen, pretrained encoders into a single network~\cite{sled2026,mind2026}, regressing teacher embeddings to avoid the spatial false negatives of contrastive training and to combine unpaired modalities cheaply. \method likewise distills frozen encoders, but replaces globally shared weights with per-territory codes, enabling local updates and modular modality layers without disturbing existing representations (Sections~\ref{sec:updates} and~\ref{sec:modalities}).

\paragraph{Hybrid Earth Fields and Global Grids.}
Explicit embedding fields such as AlphaEarth~\cite{alphaearth2025} and TESSERA~\cite{tesserav2_2026} store an embedding at every 10\,m pixel, preserving fine detail at massive storage cost~\cite{pff2026}, which location encoders, like ours, aim to alleviate. Hybrid fields bridge implicit and explicit forms by pairing local features with a small decoder~\cite{neuralfields2022,instantngp2022}. Recent geospatial models follow this paradigm: concurrent Planetary Feature Fields (PFF)~\cite{pff2026} fit fixed-resolution factored grids~\cite{tensorf2022,kplanes2023} with one decoder per product and $\sim$82\,km tile, while TTE~\cite{tte2026} softly blends latent codes at learnable spherical sites. Rather than planar tiles or unstructured sites, discrete global grids such as S2~\cite{s2geometry}, H3~\cite{h3}, ISEA~\cite{sahr2003dggs}, and HEALPix~\cite{healpix2005} partition the sphere directly, with prior work embedding fixed cells across built-environment~\cite{hex2vec2021,s2vec2026} and atmospheric~\cite{mirowski2024neural} fields, or subdividing cells where observations are dense~\cite{planet2016,pigeon2024}. \method builds on HEALPix, merging semantically similar neighbors into disjoint territories with a single global decoder to support fast, exact polygon queries (Section~\ref{sec:queries}) with a lightweight model.

\section{\method: A Lightweight, High-Resolution, and Modular Hybrid Location Encoder}
\label{sec:method}

Section~\ref{sec:representation} introduces how \method represents and fits the Earth with \textit{territories}, followed by the four capabilities this structure enables: local updates (Section~\ref{sec:updates}), modular modalities (Section~\ref{sec:modalities}), exact regional queries (Section~\ref{sec:queries}), and adaptive integration (Section~\ref{sec:integration}).

\subsection{Territories: Representing and Fitting the Earth}
\label{sec:representation}

Our goal is a location encoder of the Earth that is compact yet flexible, one that absorbs high-resolution data efficiently and supports downstream tasks that generalize to unseen regions. As new data keeps arriving, it should also let practitioners update a region of interest, such as one after a wildfire, without disturbing the representation of any other.

Formally, we tile the Earth with the equal-area cells of HEALPix~\cite{healpix2005} and merge neighboring cells that are semantically similar into \textit{territories}, \method's modeling unit. A label $\ell(c)\in\{1,\dots,T\}$ assigns each cell $c$ to one of $T$ territories (Figure~\ref{fig:teaser}). Each territory $t$ holds a short code $z_t\in\mathbb{R}^k$, and one small decoder $D:\mathbb{R}^k\to\mathbb{R}^d$, shared by all territories, turns codes into embeddings, so the embedding of a location $x$ is
\begin{equation}
  e(x)=D\big(z_{\ell(x)}\big),
  \label{eq:terrapix}
\end{equation}
where $\ell(x)$ is the territory of $x$'s cell. Unlike an implicit location encoder, the decoder never sees a location: $x$ enters only through its territory's code.

\label{sec:fitting}We fit \method on dense satellite imagery. Like prior location encoders~\cite{mind2026,sled2026}, we learn from a frozen, pretrained satellite foundation model, which embeds each satellite image \textit{chip} at location $x_i$ as $y_i\in\mathbb{R}^d$. The reconstruction error of a territory field is
\begin{equation}
  \mathcal{L}=\sum_{t}\;\sum_{i:\,\ell(x_i)=t}\big\|D(z_t)-y_i\big\|^2.
  \label{eq:loss}
\end{equation}
Minimizing $\mathcal{L}$ alone would give every cell its own code, yielding a massive dense grid rather than a lightweight location encoder. Because neighboring cells over uniform landscapes carry redundant information, we instead balance reconstruction error against model size by minimizing $\mathcal{L} + \lambda T$---reconstruction error plus a storage cost $\lambda$ per territory---through a simple two-stage framework (Figure~\ref{fig:schematic}a).

\noindent\textbf{Stage 1: Partition.} We first group neighboring cells into semantically coherent territories directly from their satellite embeddings. Starting from one territory per cell, we project each chip's embedding onto the top $k$ principal components and represent each territory $t$ by its chip mean $m_t \in \mathbb{R}^k$. Under this PCA representation, merging two neighboring territories $a$ and $b$ increases squared reconstruction error by Ward's cost~\cite{ward1963hierarchical}:
\begin{equation}
  \Delta(a,b) = \frac{n_a n_b}{n_a+n_b}\,\big\|m_a - m_b\big\|^2,
  \label{eq:ward}
\end{equation}
where $n_a, n_b$ are their chip counts. Intuitively, merging two small or visually similar regions adds little error. Merging two large, distinct ones (such as a city and adjacent farmland) is costly. Because each merge removes one territory, it changes our objective $\mathcal{L} + \lambda T$ by $\Delta(a,b) - \lambda$, improving the objective if and only if $\Delta(a,b) < \lambda$. We therefore perform greedy descent on $\mathcal{L} + \lambda T$, repeatedly merging the neighboring pair with the smallest $\Delta(a,b)$ until no remaining merge can lower the objective ($\Delta(a,b) \ge \lambda$). A larger $\lambda$ penalizes territories more heavily, yielding fewer, coarser territories.

\noindent\textbf{Stage 2: Fit.} With the territories (and $T$) fixed, we train the codes $z$ and decoder $D$ jointly on $\mathcal{L}$ by gradient descent, initializing $z$ from the territory means and $D$ from the PCA reconstruction plus a small MLP correction. Because Stage~1 has already grouped cells into coherent territories, the within-territory variance is minimal, so fitting converges in minutes (Section~\ref{sec:exp-speed}). We note that while the two stages could be alternated to refine the partition with the learned decoder, we keep them separate for simplicity and leave joint optimization for future work.

Finally, the merge weighs all variance alike, whether in a city or in farmland. However, we note that the merge can be biased toward what an application cares about. Weighting each chip by the population around it, for example, keeps territories finer where people live, which improves tasks about them, such as income and health (supplementary material, Section~\ref{sec:suppl-ablations}).

\subsection{Local Updates} 
\label{sec:updates}
Earth keeps changing: fires, floods, and new construction. As \method is local (Section~\ref{sec:representation}), it takes in such changes where they happen. Let $A$ be the cells that new images cover and $\mathcal{N}_A$ their new chips. While every cell outside $A$ keeps its label, $\ell'(c)=\ell(c)$, the cells of $A$ are partitioned anew by Stage~1 on $\mathcal{N}_A$ alone, at a price $\lambda'$ set by the request, so that an area can be refreshed in finer detail than the global fit where it matters, as in an emergency (Section~\ref{sec:exp-updates}). Only the codes of these new territories $\mathcal{T}_A$ are then fit, with the decoder frozen (Figure~\ref{fig:schematic}b):
\begin{equation}
  \min_{\{z_t\}_{t\in\mathcal{T}_A}}\;\sum_{t\in\mathcal{T}_A}\;\sum_{i:\,\ell'(x_i)=t}\big\|D(z_t)-y_i\big\|^2.
  \label{eq:update}
\end{equation}
Since every territory keeps its code outside $A$, even one that $A$ cuts, the embedding outside $A$ is unchanged, and anything built on \method elsewhere, such as a trained probe or a stored embedding, stays valid without retraining.

\subsection{Modular Layers on Satellite Territories}
\label{sec:modalities}

\begin{figure}[t]
  \centering
  \includegraphics[width=0.95\linewidth]{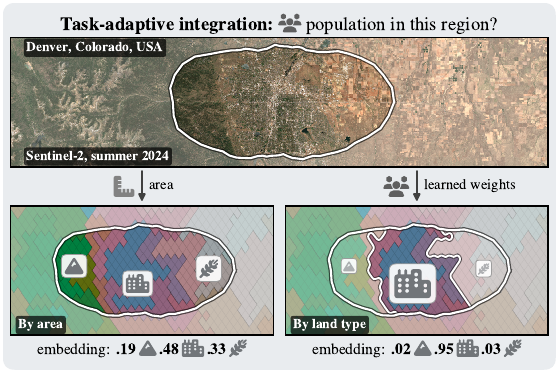}
  \caption{\textbf{Adaptive integration.} A user draws a polygon around Denver and asks about its population, which lives mostly in the metro area rather than in the mountains to the west or the farmland to the east. \method's area average (left) weighs each kind of land by its area, while its adaptive integration (right) uses coarser merges of its territories (Section~\ref{sec:integration}) to weigh the parts the question concerns, here the city.}
  \label{fig:farmland}
  \vspace{-6mm}
\end{figure}

Recent location encoders combine several modalities of Earth information, such as the view from the sky, the view on the ground, and climate~\cite{mind2026}. Their modalities, however, are fixed during training: adding a new one means fine-tuning the network, which disturbs what it holds of the earlier ones (Section~\ref{sec:exp-modalities}). \method is modular instead: each modality is a layer of its own on the satellite territories, added on demand without changing the others (Figure~\ref{fig:schematic}c). More concretely, each territory, besides its satellite code $z_t$, holds a residual code $r^m_t\in\mathbb{R}^{k_m}$ for each modality $m$, and the modality's own decoder $H_m$ maps both codes to its embedding:
\begin{equation}
  D_m(t) = H_m\big([z_t;\, r^m_t]\big).
  \label{eq:layer}
\end{equation}

Because the satellite code already captures information relevant to other modalities (for instance a desert's appearance implies its climate), $r^m_t$ only needs to add what it misses. Moreover, a territory without data simply keeps that prediction ($r^m_t=0$). Since $H_m$ and the codes $r^m_t$ are trained with the satellite layer ($z_t$ and $D$) frozen, adding a modality leaves the satellite layer and every other modality unchanged. \method's embedding, then, concatenates the modalities. For sparse modalities such as ground photos, which cluster in cities, we also learn a residual code at a coarser surrounding HEALPix cell. Each territory smoothly falls back to this coarser cell when it has few photos, and to its satellite code when the surrounding cell is sparse as well (Supplementary~\ref{sec:suppl-ablations}). 


\subsection{Querying \method}
\label{sec:queries}

Many questions about the Earth concern a region rather than a point, such as a county, a farm, or any hand-drawn outline. Moreover, practitioners often ask them on a laptop without a GPU. However, because an implicit location encoder embeds only points, answering a regional query requires sampling many points inside the region and running the network on each, which can be slow and yield a noisy estimate. In \method, all cells in a territory share one embedding, so the exact area average over the equal-area cells inside a region $R$ collapses to a weighted sum over the territories it covers:
\begin{equation}
  e(R) = \sum_{t \in \mathcal{T}(R)} a_t(R)\, D(z_t),
  \label{eq:region}
\end{equation}
where $\mathcal{T}(R)$ is the set of territories intersecting $R$ and $a_t(R)$ is the fraction of $R$'s cells in territory $t$. Because $R$ typically spans far fewer territories than cells, decoding $D(z_t)$ is cheap---and since the set of territories is finite, all territory embeddings can also be decoded once on load and cached. What remains is computing the area fractions $a_t(R)$, which we do row by row over HEALPix cells using a scanline algorithm whose cost grows with the region's boundary rather than its area (refer to supplementary material, Section~\ref{sec:suppl-queries} for further details).

Point benchmarks, by contrast, span scales from fine local tasks like land cover to broad ones like ecoregions~\cite{mind2026}. A point query on \method captures the detail of the point's own territory but carries little information from the surrounding area. To bridge these scales, we also query disks of radius 20, 80, and 320\,km around each point via Eq.~\ref{eq:region}. Each target then selects its best scale on its training data (Section~\ref{sec:setup}). We call this strategy \textit{adaptive-scale point queries}.

\begin{table*}[t]  
  \centering
  \footnotesize
  \setlength{\tabcolsep}{2.6pt}
  \begin{tabular}{@{}l@{\hspace{4pt}}lccccc>{\hspace{2.6pt}}ccccc>{\hspace{2.6pt}}ccccc@{}}
    \toprule
    &  & \multicolumn{5}{c}{Socioeconomic (26), $R^2$} & \multicolumn{5}{c}{Environmental (10), $R^2$} & \multicolumn{5}{c}{Land cover (16), accuracy (\%)} \\
    \cmidrule(r{6pt}){3-7} \cmidrule(r{6pt}){8-12} \cmidrule{13-17}
    Method & Data & Rand. & 2$^\circ$ & 10$^\circ$ & 20$^\circ$ & 40$^\circ$
           & Rand. & 2$^\circ$ & 10$^\circ$ & 20$^\circ$ & 40$^\circ$
           & Rand. & 2$^\circ$ & 10$^\circ$ & 20$^\circ$ & 40$^\circ$ \\
    \midrule
    Coord.\ IDW & \dnone\dnone\dnone\dnone & \textbf{0.616} & 0.311 & 0.037 & $-$0.036 & $-$0.170 & 0.827 & 0.756 & 0.575 & 0.416 & 0.238 & 67.7 & 62.8 & 55.7 & 53.0 & 51.2 \\
    \midrule
    SatCLIP~\cite{satclip2025} & \dsat\dnone\dnone\dnone & 0.432 & 0.265 & 0.006 & $-$0.032 & $-$0.258 & 0.691 & 0.661 & 0.534 & 0.458 & 0.358 & 63.8 & 60.8 & 55.0 & 52.4 & 51.9 \\
    TTE~\cite{tte2026} & \dsat\dnone\dnone\dnone & 0.474 & 0.286 & 0.063 & $-$0.024 & $-$0.233 & 0.796 & 0.769 & 0.682 & 0.599 & 0.535 & 66.2 & 62.5 & 58.2 & 55.8 & 54.7 \\
    GeoCLIP~\cite{geoclip2023} & \dnone\dphoto\dnone\dnone & 0.480 & 0.378 & 0.200 & 0.203 & 0.038 & 0.706 & 0.684 & 0.572 & 0.496 & 0.433 & 63.5 & 60.6 & 56.0 & 54.6 & 54.2 \\
    Climplicit~\cite{climplicit2025} & \dnone\dnone\dclim\dnone & 0.508 & 0.303 & 0.013 & $-$0.050 & $-$0.320 & 0.802 & 0.776 & 0.651 & 0.547 & 0.499 & 66.7 & 63.2 & 57.1 & 54.6 & 52.8 \\
    \midrule
    MIND+CP~\cite{mind2026} & \dsat\dphoto\dclim\dbird & 0.572 & 0.397 & 0.207 & 0.165 & 0.003 & 0.827 & 0.798 & 0.746 & 0.692 & 0.638 & 67.8 & 64.6 & 59.9 & 57.8 & 56.3 \\
    \midrule
    \rowcolor{cvprblue!6}\multicolumn{17}{@{}l}{\textbf{\method (ours)}} \\
    \rowcolor{cvprblue!6}\quad Satellite, at the point & \dsat\dnone\dnone\dnone & 0.477 & 0.382 & 0.193 & 0.180 & 0.015 & 0.769 & 0.759 & 0.676 & 0.610 & 0.584 & 65.6 & 63.9 & 61.0 & 59.4 & 58.4 \\
    \rowcolor{cvprblue!6}\quad + adaptive-scale queries & \dsat\dnone\dnone\dnone & 0.537 & 0.423 & 0.200 & 0.173 & 0.020 & 0.824 & 0.813 & 0.743 & 0.673 & 0.631 & 68.4 & 66.3 & 63.2 & 61.2 & 59.6 \\
    \rowcolor{cvprblue!6}\quad + ground photos & \dsat\dphoto\dnone\dnone & 0.569 & 0.458 & 0.266 & 0.265 & 0.098 & 0.833 & 0.821 & 0.766 & 0.711 & 0.664 & \textbf{69.0} & \textbf{66.8} & 63.7 & \textbf{61.9} & 59.8 \\
    \rowcolor{cvprblue!14}\quad + climate & \dsat\dphoto\dclim\dnone & 0.571 & \textbf{0.460} & \textbf{0.269} & \textbf{0.270} & \textbf{0.109} & \textbf{0.848} & \textbf{0.839} & \textbf{0.799} & \textbf{0.746} & \textbf{0.702} & \textbf{69.0} & \textbf{66.8} & \textbf{63.9} & \textbf{61.9} & \textbf{60.0} \\
    \bottomrule
  \end{tabular}
  \caption{\textbf{CoordBench Performance.} MIND's 52 benchmarks~\cite{mind2026} by category (number of datasets) spanning a diverse set of queries about the Earth. \datakey}
  \vspace{-4mm}
  \label{tab:coordbench}

\end{table*}

\subsection{Adaptive Integration}
\label{sec:integration}

A region's embedding (Eq.~\ref{eq:region}) is a plain average over its area. However, many regional tasks depend on only part of the region: income and health, for example, depend on where people live (Figure~\ref{fig:farmland}). Such tasks instead need an average under a task-specific measure $\mu$:
\begin{equation}
  e_\mu(R) = \frac{1}{\mu(R)} \int_R e(x)\, d\mu(x),
  \label{eq:measure}
\end{equation}
\begin{figure*}[t]
  \centering
  \includegraphics[width=0.9\linewidth]{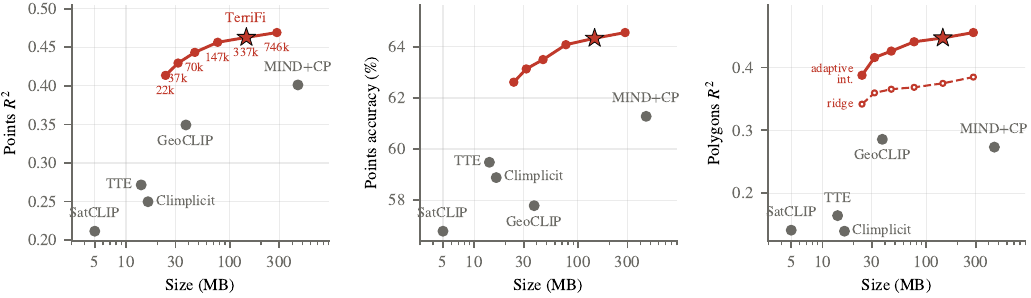}
  \caption{\textbf{\method leads at every size, down to 24\,MB.} We vary \method's number of territories, and with it its size, through the merge price $\lambda$ (Eq.~\ref{eq:ward}), from 22{,}294 territories (24\,MB) to 745{,}569 (285\,MB), and compare it with the other location encoders at their own sizes. \method leads on every task group at every size, even when compressed. Refer to Section~\ref{sec:main} for further discussion.}
  \label{fig:compression}
  \vspace{-2mm}
\end{figure*}

where $e(x)$ is the embedding at $x$ (Eq.~\ref{eq:terrapix}) and $\mu$ weights each location by its relevance to the task. Uniform area averaging (Eq.~\ref{eq:region}) corresponds to a uniform $\mu$ that weights every part of $R$ equally. \method, however, provides a natural discrete proxy for task-specific $\mu$: merging territories further, across any pair rather than only neighbors, groups them into $K$ coarse \textit{land types} (such as cities or farmland). \method then learns $\mu$ by assigning each land type $j$ a positive weight $w_j$, learned from the task's training labels (refer to Supplementary~\ref{sec:suppl-polygons} for further details). Because every territory $t$ inherits the weight of its land type $\kappa(t)$, Eq.~\ref{eq:measure} remains a weighted sum over territories:
\begin{equation}
  e_w(R) = \frac{\sum_{t \in \mathcal{T}(R)} a_t(R)\, w_{\kappa(t)}\, D(z_t)}{\sum_{t \in \mathcal{T}(R)} a_t(R)\, w_{\kappa(t)}},
  \label{eq:integration}
\end{equation}
which reduces to the plain average when all weights are equal. Figure~\ref{fig:farmland} shows this process in motion: for a census task over a polygon around Denver, the city covers 48\% of the area, so the plain average draws half of the region's embedding from the mountains and plains. The learned weights, however, draw 95\% of the embedding from the city.

\section{Experiments}
\label{sec:experiments}

\subsection{Setup}
\label{sec:setup}

\noindent\textbf{Data and implementation.} \method tiles the Earth with HEALPix cells at level 11, about 50.3M cells 3.2\,km across. Its satellite layer is fit to the Panopticon~\cite{panopticon2025} embeddings ($d=768$) from Major TOM's~\cite{majortom2024} 21.6M Sentinel-2 chips (about 1.6 for each of the 13.8M cells they cover), which at a price $\lambda=1.4$ gives $T=336{,}742$ territories with codes of $k=64$ numbers. Its ground layer is fit to 2.7M outdoor photos of MP-16~\cite{mp16_2018}, embedded by CLIP ViT-L/14~\cite{clip2021} ($k_m=64$), and its climate layer to 44 monthly statistics of CHELSA 1981--2010~\cite{chelsa2017} ($k_m=8$). Each territory thus stores $64+64+8=136$ numbers and decodes to $768+768+44=1{,}580$. Each decoder's MLP correction has two layers, with 512 hidden units and a GELU activation.

\noindent\textbf{Point evaluations.} We use MIND's 52 point benchmarks and protocol~\cite{mind2026}: 36 regression datasets ($R^2$) and 16 classification datasets (accuracy), split at random and by held-out spatial blocks of 2 to 40$^\circ$, and probed by ridge regression (MIND+CP by its chunked-penalty probe, as published). \method is read at the point or over disks of 20, 80, and 320\,km around it (Section~\ref{sec:queries}), each target taking the point, one disk, or the average of all four, as chosen on inner folds of its training data. Reading the baselines over disks as well adds little (supplementary material, Section~\ref{sec:suppl-points}), as their representations are already smooth (Figure~\ref{fig:representations}).

\noindent\textbf{Polygon evaluations.} US-PolyBench uses polygons built from ZIP codes and counties across the contiguous United States, from 100\,km$^2$ to over 100{,}000\,km$^2$, and asks seven questions, each an average over the polygon weighted by one variable, a measure as in Eq.~\ref{eq:measure}: census (income, home value, and population density) and health~\cite{pdfm2024} weighted by population, housing (detached, old, and new homes)~\cite{acs2023} by homes, forest maturity and forest productivity by forest~\cite{fia2026}, slope by cropland~\cite{copernicusdem2022,cdl2011}, and crop yields by harvested area~\cite{nass2024census}. Each target describes the part's distribution: its mean, spread, and 10th and 90th percentiles. Polygons are held out by spatial blocks of 10 and 20$^\circ$. Point encoders are summarized over random points drawn uniformly over each polygon's area, as many as each encoder needs for its sampling noise to stay under 1\% of its pooled features' variation across polygons (512 for most, 1{,}024 for our retrained MIND baseline, and 2{,}048 for GeoCLIP), while \method integrates exactly over its cells, with or without adaptive integration (on $K=48$ land types, merged at $\lambda=23{,}000$); all are probed by ridge regression, and MIND also by its chunked-penalty probe (MIND+CP). Refer to the supplementary material, Section~\ref{sec:suppl-polygons}, for further details.

\begin{table}[t]
  \centering
  \footnotesize
  \setlength{\tabcolsep}{1.9pt}
  \begin{tabular}{@{}l@{\hspace{3pt}}lcc>{\hspace{3pt}}cc@{}}
    \toprule
     &  & \multicolumn{2}{c}{Socioeconomic} & \multicolumn{2}{c}{Environmental} \\
    \cmidrule(r{6pt}){3-4} \cmidrule{5-6}
    Method & Data & 10$^\circ$ & 20$^\circ$ & 10$^\circ$ & 20$^\circ$ \\
    \midrule
    SatCLIP~\cite{satclip2025} & \dsat\dnone\dnone\dnone & 0.148 & 0.059 & 0.292 & 0.080 \\
    TTE~\cite{tte2026} & \dsat\dnone\dnone\dnone & 0.157 & 0.032 & 0.338 & 0.113 \\
    GeoCLIP~\cite{geoclip2023} & \dnone\dphoto\dnone\dnone & 0.380 & 0.303 & 0.354 & 0.162 \\
    Climplicit~\cite{climplicit2025} & \dnone\dnone\dclim\dnone & 0.160 & 0.007 & 0.308 & 0.072 \\
    MIND+CP~\cite{mind2026} & \dsat\dphoto\dclim\dbird & 0.334 & 0.256 & 0.390 & 0.160 \\
    \midrule
    \rowcolor{cvprblue!6}\multicolumn{6}{@{}l}{\textbf{\method (ours)}} \\
    \rowcolor{cvprblue!6}\hspace{0.5em}Satellite, plain avg. & \dsat\dnone\dnone\dnone & 0.324 & 0.220 & 0.460 & 0.292 \\
    \rowcolor{cvprblue!6}\hspace{0.5em}+ photos and climate & \dsat\dphoto\dclim\dnone & 0.402 & 0.334 & 0.458 & 0.315 \\
    \rowcolor{cvprblue!14}\hspace{0.5em}+ adaptive integration & \dsat\dphoto\dclim\dnone & \textbf{0.505} & \textbf{0.428} & \textbf{0.523} & \textbf{0.378} \\
    \bottomrule
  \end{tabular}
  \caption{\textbf{US-PolyBench Performance.} Regional queries that ask socioeconomic (census, health, housing) and environmental (forest maturity, productivity, slope, crop yields) questions over U.S. polygons ($R^2$). \datakey}
  \label{tab:polygons}
  \vspace{-4mm}
\end{table}

\noindent\textbf{Baselines.} We compare with the location encoders evaluated by MIND~\cite{mind2026}, as released and trained on their own data. Tables~\ref{tab:coordbench} and~\ref{tab:polygons} show the most widely used and the strongest of them; the supplementary material lists all of them at points (Table~\ref{tab:coordbench-full}).

\subsection{Main Results}
\label{sec:main}

\noindent\textbf{\method outperforms every location encoder at points, at a third of the size.} Table~\ref{tab:coordbench} shows that \method is ahead of every prior location encoder in all three categories (socioeconomic, environmental, and land cover) on every held-out block size, at 145\,MB against MIND+CP's 454\,MB. Satellite imagery alone, read by adaptive-scale queries, is already on par with MIND+CP, which is trained on four sources: it is ahead in 9 of the 15 cells, including land cover on every split, and behind elsewhere by at most 0.035. This supports our premise that location encoders are best fit to dense representations and then queried efficiently at the scale each task needs. Environmental targets, which vary over broad areas, benefit most from this (up to 0.07\,$R^2$ over reading at the point). Adding modalities helps further: ground photos most on socioeconomic targets (up to 0.09\,$R^2$ at 20$^\circ$ blocks), and climate on environmental ones (up to 0.04).

\noindent\textbf{\method leads on US-PolyBench.} On polygons (Table~\ref{tab:polygons}), \method with its three layers is ahead of every prior encoder in every category and block size even with a plain area average, which needs no task-specific weighting. Adaptive integration then further improves performance, adding 0.06--0.10\,$R^2$ in every category and block size, as a coarser merge of our territories serves as a proxy for each question's measure (Eq.~\ref{eq:measure}), such as population for census and health. Qualitatively, the learned weights closely recover each task's underlying ground-truth measure---population for census and health, tree canopy for forest tasks, and cropland for slope and yields---from task labels alone (Supplementary~\ref{sec:suppl-polygons}, Figure~\ref{fig:attention}). 

\noindent\textbf{\method stays ahead at every size, down to 24\,MB.} The merge price $\lambda$ sets the number of territories, and with it \method's size (by default, $\lambda=1.4$). Figure~\ref{fig:compression} varies it from 16 times to half the default, from 22{,}294 territories and 24\,MB to 745{,}569 territories and 285\,MB in all. At every size, \method stays ahead of every location encoder on points and polygons alike, including the strongest prior one, MIND+CP, at 454\,MB. With the number of codes fixed, Table~\ref{tab:grid} shows that territories also beat a uniform grid of HEALPix cells in every category at points and in both polygon categories. This is likely because each territory distills the chips of a semantically coherent region, which is easier than distilling the more varied chips of a uniform cell. This is confirmed by the first column of Table~\ref{tab:grid}, which shows better reconstruction of held-out chips (0.583 against 0.557~$R^2$). 

\noindent\textbf{Nonlinear decoding is essential.} Stage~2 trains the territories' codes together with the decoder: a linear map that starts as the PCA reconstruction, plus an MLP correction. Against a linear decoder alone, trained in the same way (Table~\ref{tab:components}), the MLP correction adds 0.06--0.08~$R^2$ and 2.8 points of accuracy at points and 0.03--0.04~$R^2$ in the two polygon categories, so the nonlinear correction is essential.

\begin{table}[t]
  \centering
  \footnotesize
  \setlength{\tabcolsep}{3.4pt}
  \begin{tabular}{@{}lc>{\hspace{4pt}}ccc>{\hspace{4pt}}cc@{}}
    \toprule
    & Chips & \multicolumn{3}{c}{Points} & \multicolumn{2}{c}{Polygons} \\
    \cmidrule(r{6pt}){2-2} \cmidrule(r{6pt}){3-5} \cmidrule{6-7}
    & Recon. & Socio. & Env. & Land & Socio. & Env. \\
    \midrule
    Uniform grid & 0.557 & 0.249 & 0.729 & 62.6 & 0.236 & 0.309 \\
    \rowcolor{cvprblue!6}\method & \textbf{0.583} & \textbf{0.264} & \textbf{0.737} & \textbf{63.5} & \textbf{0.272} & \textbf{0.377} \\
    \bottomrule
  \end{tabular}
  \caption{\textbf{Territories against a uniform grid.} \method's satellite layer (points by adaptive-scale queries, polygons by a plain area average) against a uniform grid of HEALPix cells (order 8, cells of about 25\,km) with as many codes (248{,}931 territories against 248{,}773 cells), fit to the same chips with the same training and decoder. Recon.: $R^2$ of reconstructing held-out satellite chips.}
  \label{tab:grid}
  \vspace{-2mm}
\end{table}

\begin{table}[t]
  \centering
  \footnotesize
  \setlength{\tabcolsep}{3.0pt}
  \begin{tabular}{@{}lccc>{\hspace{4pt}}cc@{}}
    \toprule
    & \multicolumn{3}{c}{Points} & \multicolumn{2}{c}{Polygons} \\
    \cmidrule(r{6pt}){2-4} \cmidrule{5-6}
    Decoder & Socio. & Env. & Land & Socio. & Env. \\
    \midrule
    Linear & 0.209 & 0.662 & 61.0 & 0.233 & 0.343 \\
    \rowcolor{cvprblue!6}Linear + MLP (\method) & \textbf{0.270} & \textbf{0.737} & \textbf{63.8} & \textbf{0.272} & \textbf{0.376} \\
    \bottomrule
  \end{tabular}
  \caption{\textbf{Ablations of \method.} \method's decoder, a linear map plus an MLP correction, against a linear decoder alone, for the satellite layer only: points by adaptive-scale queries, polygons by a plain area average (ridge).}
  \label{tab:components}
  \vspace{-6mm}
\end{table}

\begin{figure*}[t]
  \centering
  \includegraphics[width=\textwidth]{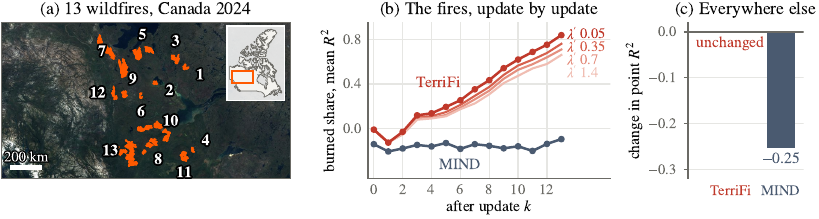}
  \caption{\textbf{\method learns each update and forgets nothing.} We update \method and MIND, an implicit location encoder, with new imagery of 13 wildfires in Canada in 2024 (a), one fire at a time. (b) Thanks to its local structure, \method learns the fires as they arrive (lighter lines: lower-resolution updates, at higher prices $\lambda'$), while MIND barely improves. (c) Everywhere else, \method is unchanged, while the predictors built on MIND's embeddings degrade. MIND is trained on the same data as \method, at the same size (Section~\ref{sec:exp-updates}).}
  \label{fig:updates}
\end{figure*}

\begin{figure}[t]
  \centering
  \includegraphics[width=\linewidth]{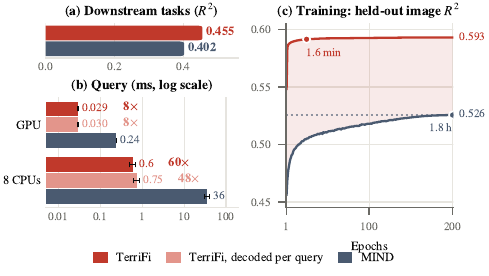}
  \caption{\textbf{More accurate, and faster to query and to train.} \method against MIND, an implicit location encoder trained on the same data at the same size: (a) regression $R^2$ on the downstream tasks; (b) mean time to answer a polygon query, on an H100 GPU and on 8 CPU threads, with \method's embeddings cached or decoded per query; (c) reconstruction $R^2$ on held-out satellite chips during training (Section~\ref{sec:exp-speed}).}
  \label{fig:speed}
  \vspace{-4mm}
\end{figure}

\subsection{Local, Efficient, and Modular Encoder}
\label{sec:capabilities}

\method differs from an implicit location encoder in what its structure allows: it is modular, as a new modality is added without changing those already held; local, as an update changes only the place it covers; and efficient, as a query sums the embeddings of the few territories it covers. To separate these properties from the data, we compare \method with MIND~\cite{mind2026}, an implicit location encoder (residual SIREN~\cite{siren2020}) retrained with MIND's recipe on the same data as \method at about the same size (142\,MB). We adapt its number of epochs and its learning rate to our larger data, and refer to the supplementary material (Section~\ref{sec:suppl-implicit}) for further details on optimization.

\noindent\textbf{\method is more accurate, and far faster to train and to query.}\label{sec:exp-speed} Figure~\ref{fig:speed} shows that \method does not trade accuracy for speed: on the same data, it is both more accurate than MIND and far faster. Averaged over points and polygons, it reaches a regression $R^2$ of 0.455 against MIND's 0.402. It also trains faster: it reconstructs held-out satellite chips with an $R^2$ of 0.59 within 25 epochs (1.6 minutes on one H100), whereas MIND, fit to the same chips at about the same size, gains slowly over 200 epochs (1.8 hours) and settles at 0.53, below \method after its first epoch (Figure~\ref{fig:speed}c). Averaged over polygons of every size and with its embeddings cached, it answers a query 8$\times$ faster than MIND on an H100 GPU and $60\pm5\times$ faster on 8 CPU threads (up to 11$\times$ and 139$\times$, depending on the polygon's size). The times exclude parsing the outlines from their stored format, which is the same for both methods. Without the cache, decoding each query's territories as it goes, it stays 8$\times$ and $48\pm3\times$ faster, while holding 193\,MB instead of 2.6\,GB. The difference between the two models lies in the work per query. MIND runs its network at every point it samples (256 to 1{,}024 a polygon, the fewest that keep its features reliable at each size), about 71 MFLOPs a point and 20 GFLOPs a polygon on average, while \method runs its small decoders once per territory the polygon covers, about 2.2 MFLOPs a territory and 0.6 GFLOPs a polygon, and not at all with its cache. The gap in time is smaller than the gap in arithmetic, because most of \method's remaining time goes to finding the polygon's cells.

\noindent\textbf{\method learns local dense changes without forgetting.}\label{sec:exp-updates} When a disaster strikes, a location encoder should reflect it within weeks. Retraining on all earlier observations, here 21.6M satellite images, 2.7M photos, and global climate, would not only be costly to repeat for each event but would also defeat the purpose of a location encoder, which is meant to stand in for that data. As a result, an update must work from the new images alone without disturbing the rest of the Earth. To that end, we update \method and MIND with new Sentinel-2 imagery of 13 wildfires in northwestern Canada, one after another in the order the fires ended (Figure~\ref{fig:updates}). At its default resolution ($\lambda'=1.4$), \method refits only the territories under the new images and steadily gets better at predicting the fires as imagery comes in. MIND, on the other hand, fine-tuned on the same images at the gentlest of the learning rates we tried for 300 epochs over each fire's new chips (supplementary material, Section~\ref{sec:suppl-updates}), barely improves (its burned-share $R^2$ stays between $-0.14$ and $-0.10$), likely because its representation is smooth and shared by the whole Earth, so that learning each new fire overwrites the last. Since each update also sets its own price, \method can map a critical change in finer detail than its global fit: at $\lambda'=0.05$, it reaches 0.84 (Figure~\ref{fig:updates}b). Everywhere else, \method is unchanged, so probes trained before the updates keep their scores, while MIND's lose 0.25\,$R^2$ on CoordBench (Figure~\ref{fig:updates}c): its weights serve the whole Earth, so learning one place disturbs the rest. 

\noindent\textbf{\method adds new modalities without drift.}\label{sec:exp-modalities} We add ground photos, then climate, to each model, starting from its satellite layer alone. Since \method adds each modality as a layer of its own, its earlier layers, and every predictor built on them, stay unchanged, whereas MIND must be fine-tuned on each new source, so that its predictors drift: even at the gentlest of three learning rates, once climate is added, its land-cover predictors have lost 1.9 points of accuracy and its socioeconomic ones 0.135~$R^2$. Refer to the supplementary material, Section~\ref{sec:suppl-modalities}, for further details.

\section{Conclusion}
\label{sec:conclusion}

We introduced \method, a hybrid location encoder that represents the Earth with semantically coherent territories, each holding a compact code for one shared decoder. Across 52 point benchmarks and US-PolyBench, \method shows that high spatial resolution need not sacrifice generalization: its margin over the strongest published encoder is widest in held-out regions, and ablations confirm that both content-based partitioning and nonlinear decoding are essential. Compared with an implicit encoder trained on identical data at the same size, \method trains and queries far faster, adds new modalities without drift, and maps local wildfire scars while leaving predictions elsewhere unchanged. Finally, adaptive integration improves every regional category and block size, underscoring the value of task-specific weighting over uniform sampling. Beyond downstream probing, representing the Earth as coherent territories enables interactive region-level workflows such as global similar-region search (Supplementary~\ref{sec:suppl-places}, Figure~\ref{fig:twins}), and scales naturally to finer urban territories and street-level photos (\method-Plus; Supplementary~\ref{sec:suppl-scaling}). We release our code, pretrained weights, and US-PolyBench to support future work.

\smallskip\noindent\textbf{Limitations and future work.} Two natural extensions remain. First, our two fitting stages could be coupled so that territory boundaries also adapt to the learned codes and nonlinear decoder. Second, storing richer per-territory statistics, such as within-territory variation, could further strengthen regional queries.

\section*{Acknowledgements}

This research used computing resources provided by the Microsoft AI for Good lab as well as the TGI RAILs advanced compute and data resource which is supported by the National Science Foundation (award OAC-2232860) and Taylor Geospatial.
{
    \small
    \bibliographystyle{ieeenat_fullname}
    \bibliography{main}

@String(CVPR= {IEEE Conf. Comput. Vis. Pattern Recog.})

@String(ECCV= {Eur. Conf. Comput. Vis.})

@String(TOG= {ACM Trans. Graph.})

@String(AAAI = {AAAI})

@String(CVPR  = {CVPR})

@String(ECCV  = {ECCV})

@String(TOG   = {ACM TOG})

@article{mind2026,
  title={MIND the gap: A geographic implicit neural representation with adjustable spatial scale},
  author={Corley, Isaac and Rao, Arjun and Rolf, Esther and Klemmer, Konstantin and Shelhamer, Evan and Lehmann, Nils and Ru{\ss}wurm, Marc and Mai, Gengchen and Jacobs, Nathan and Kerner, Hannah},
  journal={arXiv preprint arXiv:2609.25454},
  year={2026}
}

@inproceedings{satclip2025,
  title={Satclip: Global, general-purpose location embeddings with satellite imagery},
  author={Klemmer, Konstantin and Rolf, Esther and Robinson, Caleb and Mackey, Lester and Ru{\ss}wurm, Marc},
  booktitle={Proceedings of the AAAI Conference on Artificial Intelligence},
  volume={39},
  number={4},
  pages={4347--4355},
  year={2025}
}

@inproceedings{tte2026,
  title={Tessellating The Earth},
  author={Cher, Daniel and Iqbal, Hamza and Xing, Eric and Wei, Brian and Jacobs, Nathan},
  booktitle={European Conference on Computer Vision},
  pages={443--459},
  year={2026},
  organization={Springer}
}

@article{siren2020,
  title={Implicit neural representations with periodic activation functions},
  author={Sitzmann, Vincent and Martel, Julien and Bergman, Alexander and Lindell, David and Wetzstein, Gordon},
  journal={Advances in neural information processing systems},
  volume={33},
  pages={7462--7473},
  year={2020}
}

@article{pdfm2024,
  title={General geospatial inference with a population dynamics foundation model},
  author={Agarwal, Mohit and Sun, Mimi and Kamath, Chaitanya and Muslim, Arbaaz and Sarker, Prithul and Paul, Joydeep and Yee, Hector and Sieniek, Marcin and Jablonski, Kim and Vispute, Swapnil and others},
  journal={arXiv preprint arXiv:2411.07207},
  year={2024}
}

@inproceedings{majortom2024,
  title={Major tom: Expandable datasets for earth observation},
  author={Francis, Alistair and Czerkawski, Mikolaj},
  booktitle={IGARSS 2024-2024 IEEE international geoscience and remote sensing symposium},
  pages={2935--2940},
  year={2024},
  organization={IEEE}
}

@inproceedings{panopticon2025,
  title={Panopticon: Advancing any-sensor foundation models for earth observation},
  author={Waldmann, Leonard and Shah, Ando and Wang, Yi and Lehmann, Nils and Stewart, Adam and Xiong, Zhitong and Zhu, Xiao Xiang and Bauer, Stefan and Chuang, John},
  booktitle={Proceedings of the IEEE/CVF Conference on Computer Vision and Pattern Recognition Workshops},
  pages={2229--2239},
  year={2025}
}

@inproceedings{mp16_2018,
  title={Geolocation estimation of photos using a hierarchical model and scene classification},
  author={Muller-Budack, Eric and Pustu-Iren, Kader and Ewerth, Ralph},
  booktitle={Proceedings of the European conference on computer vision (ECCV)},
  pages={563--579},
  year={2018}
}

@article{g3_2024,
  title={G3: an effective and adaptive framework for worldwide geolocalization using large multi-modality models},
  author={Jia, Pengyue and Liu, Yiding and Li, Xiaopeng and Wang, Yuhao and Du, Yantong and Han, Xiao and Wei, Xuetao and Wang, Shuaiqiang and Yin, Dawei and Zhao, Xiangyu},
  journal={Advances in neural information processing systems},
  volume={37},
  pages={53198--53221},
  year={2024}
}

@InProceedings{clip2021,
  title = 	 {Learning Transferable Visual Models From Natural Language Supervision},
  author =       {Radford, Alec and Kim, Jong Wook and Hallacy, Chris and Ramesh, Aditya and Goh, Gabriel and Agarwal, Sandhini and Sastry, Girish and Askell, Amanda and Mishkin, Pamela and Clark, Jack and Krueger, Gretchen and Sutskever, Ilya},
  booktitle = 	 {Proceedings of the 38th International Conference on Machine Learning},
  pages = 	 {8748--8763},
  year = 	 {2021},
  editor = 	 {Meila, Marina and Zhang, Tong},
  volume = 	 {139},
  series = 	 {Proceedings of Machine Learning Research},
  month = 	 {18--24 Jul},
  publisher =    {PMLR},
  url = 	 {https://proceedings.mlr.press/v139/radford21a.html},
}

@article{pff2026,
  title={Planetary Feature Fields are Scalable Earth Representations},
  author={Rao, Arjun and Loeschcke, Sebastian and Fuller, Anthony and Corley, Isaac and Lang, Nico and Shelhamer, Evan},
  journal={arXiv preprint arXiv:2609.37784},
  year={2026}
}

@article{alphaearth2025,
  title={Alphaearth foundations: An embedding field model for accurate and efficient global mapping from sparse label data},
  author={Brown, Christopher F and Kazmierski, Michal R and Pasquarella, Valerie J and Rucklidge, William J and Samsikova, Masha and Zhang, Chenhui and Shelhamer, Evan and Lahera, Estefania and Wiles, Olivia and Ilyushchenko, Simon and others},
  journal={arXiv preprint arXiv:2507.22291},
  year={2025}
}

@article{tesserav2_2026,
  title={Tessera v2: Scaling pixel-wise earth foundation models},
  author={Feng, Zhengpeng and Jaffer, Sadiq and Shokar, Ira and Knezevic, Jovana and Ball, James and Sousa, Pedro and Elvers, Mark and Lisaius, Madeline and Atzberger, Clement and Young, Robin and others},
  journal={arXiv preprint arXiv:2607.03949},
  year={2026}
}

@article{sled2026,
  title={SLED: Scalable location encoding via distillation},
  author={Lane, Kevin and Wang, Zhongying and Rolf, Esther and Karimzadeh, Morteza},
  journal={arXiv preprint arXiv:2608.06612},
  year={2026}
}

@article{mosaiks2021,
  title={A generalizable and accessible approach to machine learning with global satellite imagery},
  author={Rolf, Esther and Proctor, Jonathan and Carleton, Tamma and Bolliger, Ian and Shankar, Vaishaal and Ishihara, Miyabi and Recht, Benjamin and Hsiang, Solomon},
  journal={Nature communications},
  volume={12},
  number={1},
  pages={4392},
  year={2021},
  publisher={Nature Publishing Group UK, London}
}

@article{geoclip2023,
  title={Geoclip: Clip-inspired alignment between locations and images for effective worldwide geo-localization},
  author={Vivanco Cepeda, Vicente and Nayak, Gaurav Kumar and Shah, Mubarak},
  journal={Advances in Neural Information Processing Systems},
  volume={36},
  pages={8690--8701},
  year={2023}
}

@inproceedings{sinr2023,
  title={Spatial implicit neural representations for global-scale species mapping},
  author={Cole, Elijah and Van Horn, Grant and Lange, Christian and Shepard, Alexander and Leary, Patrick and Perona, Pietro and Loarie, Scott and Mac Aodha, Oisin},
  booktitle={International conference on machine learning},
  pages={6320--6342},
  year={2023},
  organization={PMLR}
}

@inproceedings{csp2023,
  title={Csp: Self-supervised contrastive spatial pre-training for geospatial-visual representations},
  author={Mai, Gengchen and Lao, Ni and He, Yutong and Song, Jiaming and Ermon, Stefano},
  booktitle={International Conference on Machine Learning},
  pages={23498--23515},
  year={2023},
  organization={PMLR}
}

@article{space2vec2020,
  title={Multi-scale representation learning for spatial feature distributions using grid cells},
  author={Mai, Gengchen and Janowicz, Krzysztof and Yan, Bo and Zhu, Rui and Cai, Ling and Lao, Ni},
  journal={arXiv preprint arXiv:2003.00824},
  year={2020}
}

@article{sphere2vec2023,
  title={Sphere2Vec: A general-purpose location representation learning over a spherical surface for large-scale geospatial predictions},
  author={Mai, Gengchen and Xuan, Yao and Zuo, Wenyun and He, Yutong and Song, Jiaming and Ermon, Stefano and Janowicz, Krzysztof and Lao, Ni},
  journal={ISPRS Journal of Photogrammetry and Remote Sensing},
  volume={202},
  pages={439--462},
  year={2023},
  publisher={Elsevier}
}

@inproceedings{sphericalharmonics2024,
  title={Geographic location encoding with spherical harmonics and sinusoidal representation networks},
  author={Ru{\ss}wurm, Marc and Klemmer, Konstantin and Rolf, Esther and Zbinden, Robin and Tuia, Devis},
  booktitle={International Conference on Learning Representations},
  volume={2024},
  pages={1746--1759},
  year={2024}
}

@article{locationencodingreview2022,
  title={A review of location encoding for GeoAI: methods and applications},
  author={Mai, Gengchen and Janowicz, Krzysztof and Hu, Yingjie and Gao, Song and Yan, Bo and Zhu, Rui and Cai, Ling and Lao, Ni},
  journal={International Journal of Geographical Information Science},
  volume={36},
  number={4},
  pages={639--673},
  year={2022},
  publisher={Taylor \& Francis}
}

@article{gair2026,
  title={GAIR: Location-aware self-supervised contrastive pre-training with geo-aligned implicit representations},
  author={Liu, Zeping and Lao, Ni and Wang, Zhangyu and Jiao, Junfeng and Mai, Gengchen},
  journal={ISPRS Journal of Photogrammetry and Remote Sensing},
  volume={237},
  pages={166--182},
  year={2026},
  publisher={Elsevier}
}

@inproceedings{taxabind2025,
  title={Taxabind: A unified embedding space for ecological applications},
  author={Sastry, Srikumar and Khanal, Subash and Dhakal, Aayush and Ahmad, Adeel and Jacobs, Nathan},
  booktitle={2025 IEEE/CVF Winter Conference on Applications of Computer Vision (WACV)},
  pages={1765--1774},
  year={2025},
  organization={IEEE}
}

@article{climplicit2025,
  title={Climplicit: Climatic implicit embeddings for global ecological tasks},
  author={Dollinger, Johannes and Robert, Damien and Plekhanova, Elena and Drees, Lukas and Wegner, Jan Dirk},
  journal={arXiv preprint arXiv:2504.05089},
  year={2025}
}

@article{unigeoclip2026,
  title={UNIGEOCLIP: Unified Geospatial Contrastive Learning},
  author={Astruc, Guillaume and Trulls, Eduard and Hosang, Jan and Landrieu, Loic and Sarlin, Paul-Edouard},
  journal={arXiv preprint arXiv:2604.11668},
  year={2026}
}

@inproceedings{neuralfields2022,
  title={Neural fields in visual computing and beyond},
  author={Xie, Yiheng and Takikawa, Towaki and Saito, Shunsuke and Litany, Or and Yan, Shiqin and Khan, Numair and Tombari, Federico and Tompkin, James and Sitzmann, Vincent and Sridhar, Srinath},
  booktitle={Computer graphics forum},
  volume={41},
  number={2},
  pages={641--676},
  year={2022},
  organization={Wiley Online Library}
}

@article{instantngp2022,
  title={Instant neural graphics primitives with a multiresolution hash encoding},
  author={M{\"u}ller, Thomas and Evans, Alex and Schied, Christoph and Keller, Alexander},
  journal={ACM transactions on graphics (TOG)},
  volume={41},
  number={4},
  pages={1--15},
  year={2022},
  publisher={ACM, New York, NY, USA}
}

@article{fourierfeatures2020,
  title={Fourier features let networks learn high frequency functions in low dimensional domains},
  author={Tancik, Matthew and Srinivasan, Pratul and Mildenhall, Ben and Fridovich-Keil, Sara and Raghavan, Nithin and Singhal, Utkarsh and Ramamoorthi, Ravi and Barron, Jonathan and Ng, Ren},
  journal={Advances in neural information processing systems},
  volume={33},
  pages={7537--7547},
  year={2020}
}

@inproceedings{spectralbias2019,
  title={On the spectral bias of neural networks},
  author={Rahaman, Nasim and Baratin, Aristide and Arpit, Devansh and Draxler, Felix and Lin, Min and Hamprecht, Fred and Bengio, Yoshua and Courville, Aaron},
  booktitle={International conference on machine learning},
  pages={5301--5310},
  year={2019},
  organization={PMLR}
}

@article{ward1963hierarchical,
  title={Hierarchical grouping to optimize an objective function},
  author={Ward Jr, Joe H},
  journal={Journal of the American statistical association},
  volume={58},
  number={301},
  pages={236--244},
  year={1963},
  publisher={Taylor \& Francis}
}

@article{healpix2005,
  title={HEALPix: A framework for high-resolution discretization and fast analysis of data distributed on the sphere},
  author={Gorski, Krzysztof M and Hivon, Eric and Banday, Anthony J and Wandelt, Benjamin D and Hansen, Frode K and Reinecke, Mstvos and Bartelmann, Matthia},
  journal={The Astrophysical Journal},
  volume={622},
  number={2},
  pages={759--771},
  year={2005}
}

@article{chelsa2017,
  title={Climatologies at high resolution for the earth’s land surface areas},
  author={Karger, Dirk Nikolaus and Conrad, Olaf and B{\"o}hner, J{\"u}rgen and Kawohl, Tobias and Kreft, Holger and Soria-Auza, Rodrigo Wilber and Zimmermann, Niklaus E and Linder, H Peter and Kessler, Michael},
  journal={Scientific data},
  volume={4},
  number={1},
  pages={170122},
  year={2017},
  publisher={Nature Publishing Group}
}

@misc{worldpop2018,
  author    = {{WorldPop}},
  title     = {Global 1\,km Population},
  publisher = {University of Southampton},
  howpublished = {University of Southampton, \url{https://doi.org/10.5258/SOTON/WP00647}},
  year      = {2018},
  doi       = {10.5258/SOTON/WP00647},
  url       = {https://www.worldpop.org/doi/10.5258/SOTON/WP00647}
}

@misc{fia2026,
  author       = {{USDA Forest Service}},
  title        = {{Forest Inventory and Analysis Database}},
  howpublished = {\url{https://research.fs.usda.gov/programs/fia}},
  year         = {2026},
  note         = {Accessed 2026}
}

@misc{nass2024census,
  author       = {{USDA National Agricultural Statistics Service}},
  title        = {2022 {Census} of {Agriculture}},
  howpublished = {\url{https://www.nass.usda.gov/AgCensus/}},
  year         = {2024}
}

@misc{copernicusdem2022,
  author    = {{European Space Agency}},
  title     = {{Copernicus DEM}},
  publisher = {European Space Agency},
  howpublished = {\url{https://doi.org/10.5270/ESA-c5d3d65}},
  year      = {2022},
  doi       = {10.5270/ESA-c5d3d65}
}

@article{cdl2011,
  title={Monitoring US agriculture: the US department of agriculture, national agricultural statistics service, cropland data layer program},
  author={Boryan, Claire and Yang, Zhengwei and Mueller, Rick and Craig, Mike},
  journal={Geocarto International},
  volume={26},
  number={5},
  pages={341--358},
  year={2011},
  publisher={Taylor \& Francis}
}

@book{foley1990graphics,
  title={Computer graphics: principles and practice},
  author={Foley, James D},
  volume={12110},
  year={1996},
  publisher={Addison-Wesley Professional}
}

@misc{acs2023,
  author       = {{U.S. Census Bureau}},
  title        = {{American Community Survey} 2018--2022 5-Year Estimates},
  howpublished = {\url{https://www.census.gov/programs-surveys/acs}},
  year         = {2023}
}

@inproceedings{planet2016,
  title={Planet-photo geolocation with convolutional neural networks},
  author={Weyand, Tobias and Kostrikov, Ilya and Philbin, James},
  booktitle={European conference on computer vision},
  pages={37--55},
  year={2016},
  organization={Springer}
}

@inproceedings{tensorf2022,
  title={Tensorf: Tensorial radiance fields},
  author={Chen, Anpei and Xu, Zexiang and Geiger, Andreas and Yu, Jingyi and Su, Hao},
  booktitle={European conference on computer vision},
  pages={333--350},
  year={2022},
  organization={Springer}
}

@inproceedings{kplanes2023,
  title={K-planes: Explicit radiance fields in space, time, and appearance},
  author={Fridovich-Keil, Sara and Meanti, Giacomo and Warburg, Frederik Rahb{\ae}k and Recht, Benjamin and Kanazawa, Angjoo},
  booktitle={2023 IEEE/CVF Conference on Computer Vision and Pattern Recognition (CVPR)},
  pages={12479--12488},
  year={2023},
  organization={IEEE}
}

@misc{s2geometry,
  author       = {{Google}},
  title        = {{S2} Geometry Library},
  howpublished = {\url{https://s2geometry.io}},
  year         = {2017}
}

@misc{h3,
  author       = {Isaac Brodsky},
  title        = {{H3}: {Uber}'s Hexagonal Hierarchical Spatial Index},
  howpublished = {\url{https://www.uber.com/blog/h3/}},
  year         = {2018}
}

@article{sahr2003dggs,
  title={Geodesic discrete global grid systems},
  author={Sahr, Kevin and White, Denis and Kimerling, A Jon},
  journal={Cartography and Geographic Information Science},
  volume={30},
  number={2},
  pages={121--134},
  year={2003},
  publisher={Taylor \& Francis}
}

@inproceedings{hex2vec2021,
  title={Hex2vec: Context-aware embedding h3 hexagons with openstreetmap tags},
  author={Wo{\'z}niak, Szymon and Szyma{\'n}ski, Piotr},
  booktitle={Proceedings of the 4th ACM SIGSPATIAL International Workshop on AI for Geographic Knowledge Discovery},
  pages={61--71},
  year={2021}
}

@article{s2vec2026,
  title={S2Vec: Self-supervised geospatial embeddings for the built environment},
  author={Choudhury, Shushman and Suvarna, Chandrakumari and Tsogsuren, Iveel and Kreidieh, Abdul Rahman and Aharoni, Elad and Lu, Chun-Ta and Arora, Neha},
  journal={ACM Transactions on Spatial Algorithms and Systems},
  volume={12},
  number={3},
  pages={1--21},
  year={2026},
  publisher={ACM, New York, NY}
}

@inproceedings{pigeon2024,
  title={Pigeon: Predicting image geolocations},
  author={Haas, Lukas and Skreta, Michal and Alberti, Silas and Finn, Chelsea},
  booktitle={2024 IEEE/CVF Conference on Computer Vision and Pattern Recognition (CVPR)},
  pages={12893--12902},
  year={2024},
  organization={IEEE}
}

@article{mirowski2024neural,
  title={Neural compression of atmospheric states},
  author={Mirowski, Piotr and Warde-Farley, David and Rosca, Mihaela and Grimes, Matthew Koichi and Hasson, Yana and Kim, Hyunjik and Rey, M{\~A}{\v{S}}lanie and Osindero, Simon and Ravuri, Suman and Mohamed, Shakir},
  journal={arXiv preprint arXiv:2407.11666},
  year={2024}
}

@article{hydrobasins2013,
  title={Global river hydrography and network routing: baseline data and new approaches to study the world's large river systems},
  author={Lehner, Bernhard and Grill, G{\"u}nther},
  journal={Hydrological Processes},
  volume={27},
  number={15},
  pages={2171--2186},
  year={2013},
  publisher={Wiley Online Library}
}

@article{mtbs2007,
  title={A project for monitoring trends in burn severity},
  author={Eidenshink, Jeff and Schwind, Brian and Brewer, Ken and Zhu, Zhi-Liang and Quayle, Brad and Howard, Stephen},
  journal={Fire ecology},
  volume={3},
  number={1},
  pages={3--21},
  year={2007},
  publisher={Springer}
}

@inproceedings{osv5m2024,
  title     = {{OpenStreetView-5M}: The Many Roads to Global Visual Geolocation},
  author    = {Astruc, Guillaume and Dufour, Nicolas and Siglidis, Ioannis and Aronssohn, Constantin and Bouia, Nacim and Fu, Stephanie and Loiseau, Romain and Nguyen, Van Nguyen and Raude, Charles and Vincent, Elliot and Xu, Lintao and Zhou, Hongyu and Landrieu, Loic},
  booktitle = {Proceedings of the IEEE/CVF Conference on Computer Vision and Pattern Recognition (CVPR)},
  year      = {2024}
}
}

\clearpage
\setcounter{page}{1}
\setcounter{section}{0}\setcounter{figure}{0}\setcounter{table}{0}
\renewcommand{\thesection}{S\arabic{section}}\renewcommand{\theHsection}{S\arabic{section}}
\renewcommand{\thefigure}{S\arabic{figure}}\renewcommand{\theHfigure}{S\arabic{figure}}
\renewcommand{\thetable}{S\arabic{table}}\renewcommand{\theHtable}{S\arabic{table}}
\setcounter{equation}{0}\renewcommand{\theequation}{S\arabic{equation}}\renewcommand{\theHequation}{S\arabic{equation}}
\setcounter{algorithm}{0}\renewcommand{\thealgorithm}{S\arabic{algorithm}}\def\theHalgorithm{S\arabic{algorithm}}
\setcounter{topnumber}{1}  
\twocolumn[{%
  \centering
  \Large
  \textbf{\thetitle}\\
  \vspace{0.5em}Supplementary Material \\
  \vspace{1.0em}
  \normalsize
\begin{minipage}{\textwidth}
  \centering
  \expandafter\def\csname @captype\endcsname{figure}%
  \includegraphics[width=\textwidth]{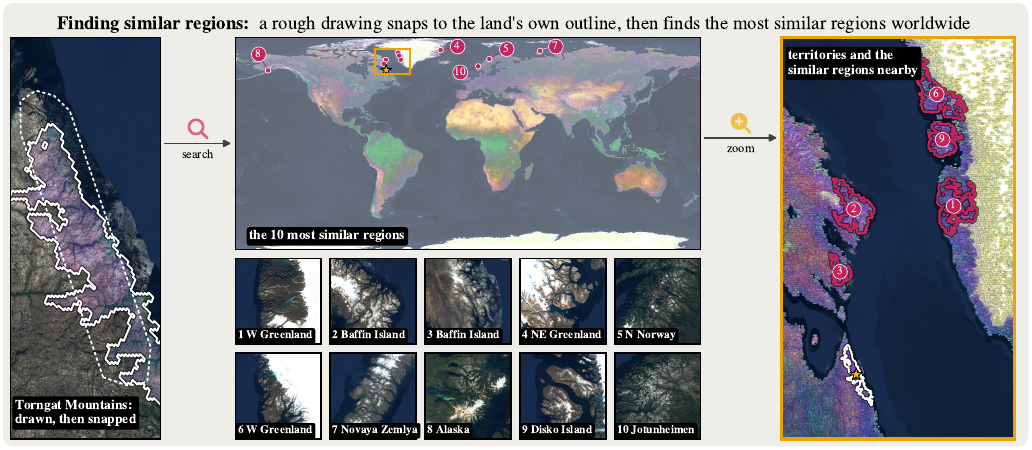}
  \caption{\textbf{Finding similar regions with \method.} Because \method models the Earth as semantically coherent territories, a user can search globally by drawing a rough polygon. \method snaps the sketch to the best-overlapping region of merged territories and retrieves the closest matches worldwide. Here, a rough strip drawn along the Torngat Mountains of northern Labrador (dashed, left) snaps to the mountain range (solid); its 10 closest matches (map and photos) are glaciated, fjord-cut coastal ranges from Baffin Island and Greenland to Norway, Novaya Zemlya, and Alaska. The zoomed view on the right (gold box on the map, territories in false color) shows that matched regions follow the local terrain rather than the query's outline.}
  \label{fig:twins}
\end{minipage}

  \vspace{1.0em}
}]

\setcounter{dbltopnumber}{2}  

\section{Finding Similar Regions}  
\label{sec:suppl-places}

\begin{table}[t]
  \centering
  \footnotesize
  \setlength{\tabcolsep}{5pt}
  \begin{tabular}{@{}lcc@{}}
    \toprule
    Area (km$^2$) & Mean emb.\ shift & Diff.\ in US-PolyBench $R^2$ \\
    \midrule
    100--1k & 0.11\% & $+$0.003 \\
    1k--10k & 0.02\% & $+$0.004 \\
    10k--100k & $<$0.01\% & $+$0.001 \\
    $>$100k & $<$0.01\% & $-$0.001 \\
    \midrule
    All & & $+$0.001 \\
    \bottomrule
  \end{tabular}
  \caption{\textbf{Error at the outline.} \method counts a cell on a polygon's outline as inside when its center is. A slower but more accurate alternative counts the fraction of the cell inside. The two make no meaningful difference. Mean emb.\ shift: how much a polygon's embedding changes between the two, relative to how much embeddings vary across polygons. Diff.\ in US-PolyBench $R^2$: the alternative's $R^2$ less \method's, by area integration over the seven tasks, by polygon size.}
  \label{tab:outline}
\end{table}

Because \method partitions the Earth into semantically coherent territories, users can search the globe by example: draw a rough polygon around a place of interest and ask where else on Earth looks like it (Figure~\ref{fig:twins}). To turn that rough sketch into a semantically coherent segment that follows the landscape, we continue Stage~1's merging beyond the base territories to form natural regions at every scale, and snap the polygon to the region it overlaps best. \method then compares this snapped region against similarly sized regions worldwide to retrieve the closest matches.

Figure~\ref{fig:twins} illustrates this search on the Torngat Mountains in northern Labrador. A rough strip drawn across the range snaps to the mountain range outline. Searching the globe returns 10 matching coastal mountain ranges across Baffin Island, Greenland, Norway, Novaya Zemlya, and Alaska, all sharing the same glaciated, fjord-lined terrain. As the zoomed view shows, these matches take whatever shape the local landscape has (a peninsula, an island, or a stretch of coast). 

\section{Region Queries}
\label{sec:suppl-queries}
\begin{figure*}[t]
  \centering
  \begin{minipage}[b]{0.64\linewidth}\centering
    \includegraphics[height=4.4cm]{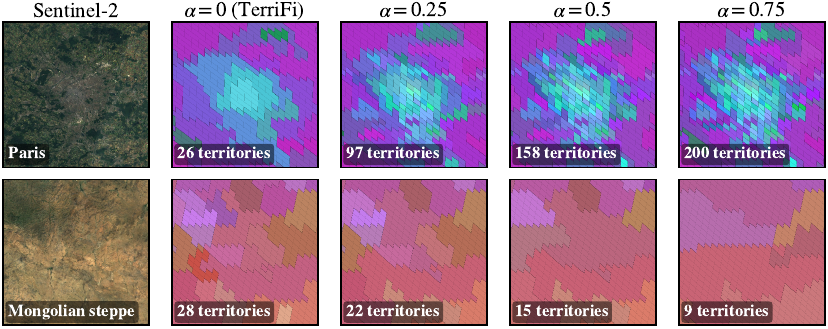}\\[-1pt]
    \footnotesize (a)
  \end{minipage}\hfill
  \begin{minipage}[b]{0.355\linewidth}\centering
    \includegraphics[height=4.4cm]{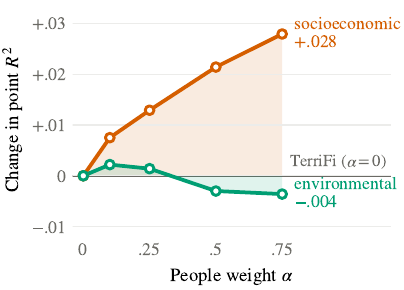}\\[-1pt]
    \footnotesize (b)
  \end{minipage}
  \caption{\textbf{Weighting the merge by population density.} \method's territories can be shaped to what a practitioner cares about. Here, the merge weighs each satellite chip by the population density around it, by a factor $\alpha$ ($\alpha=0$ is \method). (a) As $\alpha$ grows, Paris splits into finer territories (26 at $\alpha=0$ to 200 at $\alpha=0.75$), while the Mongolian steppe merges into coarser ones (28 to 9). (b) On CoordBench, socioeconomic tasks gain up to 0.028\,$R^2$, while environmental tasks dip slightly ($-$0.004\,$R^2$).}
  \label{fig:people}\label{fig:people-places}
\end{figure*}
\begin{figure*}[t]
  \centering
  \includegraphics[width=\linewidth]{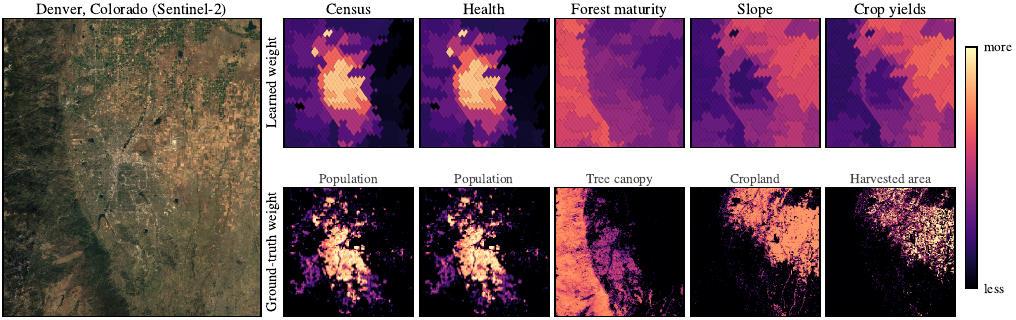}
  \caption{\textbf{Where adaptive integration looks.} Adaptive integration (Section~\ref{sec:integration}) weighs each part of a polygon by its land type, one of 48 coarser merges of \method's territories, with weights learned for each task (Eq.~\ref{eq:measure}). Around Denver (120\,km across), the top row shows the weight each territory gets for five tasks, and the bottom row the ground-truth weight each task's labels are averaged over, which adaptive integration is never given: population (WorldPop~\cite{worldpop2018}) for census and health, tree canopy (NLCD, standing in for the forest plots) for forest maturity, cropland (CDL~\cite{cdl2011}) for slope, and the harvested area of corn, soybeans, and wheat (CDL) for crop yields. The learned weights follow them: census and health weigh the city, forest maturity the forested mountains, and slope and crop yields the farmland. Brighter is more, within each panel (log scale).}
  \label{fig:attention}
\end{figure*}

\begin{figure}[t]
  \centering
  \includegraphics[width=\linewidth]{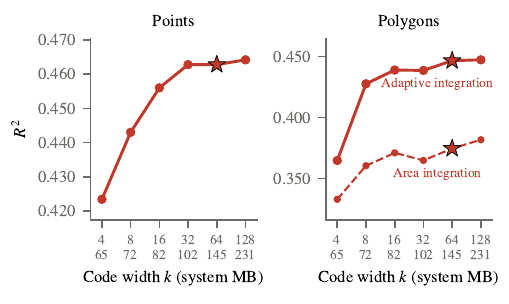}
  \caption{\textbf{Code width.} We vary the satellite code dimension $k$ at a fixed territory count (total model size in MB shown below each $k$) and evaluate on CoordBench (left) and US-PolyBench (right; adaptive integration solid, area integration dashed). The star marks \method ($k=64$). Refer to Section~\ref{sec:abl-width} for details.}
  \label{fig:width}
\end{figure}
\begin{table}[t]
  \centering
  \small
  \begin{tabular}{@{}lcc@{}}
    \toprule
    Photo residual from & $R^2$ & Acc.\ (\%) \\
    \midrule
    Territory only & 0.446 & 64.0 \\
    Territory + parent cell (\method) & \textbf{0.463} & \textbf{64.3} \\
    \bottomrule
  \end{tabular}
  \caption{\textbf{Handling sparse ground photos.} CoordBench performance when fitting each territory's photo residual from its own photos alone versus \method's two-level residual, which pools photos from the surrounding parent cell with ridge shrinkage (Eq.~\ref{eq:sparse-layer}). Refer to Section~\ref{sec:abl-sparse} for details.}
  \label{tab:sparsity}
\end{table}
\begin{table}[t]
  \centering
  \footnotesize
  \setlength{\tabcolsep}{2.3pt}
  \begin{tabular}{@{}lccccc@{}}
    \toprule
    Tasks & Point & 20\,km & 80\,km & 320\,km & Average \\
    \midrule
    Regions and biomes & \cellcolor{cvprblue!0}0 & \cellcolor{cvprblue!0}0 & \cellcolor{cvprblue!19}27 & \cellcolor{cvprblue!43}62 & \cellcolor{cvprblue!8}11 \\
    Climate & \cellcolor{cvprblue!9}12 & \cellcolor{cvprblue!12}18 & \cellcolor{cvprblue!31}45 & \cellcolor{cvprblue!1}2 & \cellcolor{cvprblue!16}23 \\
    Soil and terrain & \cellcolor{cvprblue!7}11 & \cellcolor{cvprblue!5}7 & \cellcolor{cvprblue!3}5 & \cellcolor{cvprblue!8}11 & \cellcolor{cvprblue!47}67 \\
    Health & \cellcolor{cvprblue!10}14 & \cellcolor{cvprblue!14}19 & \cellcolor{cvprblue!3}4 & \cellcolor{cvprblue!2}3 & \cellcolor{cvprblue!41}59 \\
    Living conditions & \cellcolor{cvprblue!20}28 & \cellcolor{cvprblue!4}5 & \cellcolor{cvprblue!2}3 & \cellcolor{cvprblue!6}9 & \cellcolor{cvprblue!38}55 \\
    Population, infrastructure & \cellcolor{cvprblue!47}67 & \cellcolor{cvprblue!1}1 & \cellcolor{cvprblue!0}0 & \cellcolor{cvprblue!0}0 & \cellcolor{cvprblue!23}32 \\
    Crops & \cellcolor{cvprblue!37}53 & \cellcolor{cvprblue!5}7 & \cellcolor{cvprblue!3}4 & \cellcolor{cvprblue!7}10 & \cellcolor{cvprblue!18}25 \\
    Vegetation & \cellcolor{cvprblue!51}74 & \cellcolor{cvprblue!3}5 & \cellcolor{cvprblue!0}1 & \cellcolor{cvprblue!1}1 & \cellcolor{cvprblue!14}21 \\
    Land cover and use & \cellcolor{cvprblue!58}83 & \cellcolor{cvprblue!2}2 & \cellcolor{cvprblue!2}3 & \cellcolor{cvprblue!4}5 & \cellcolor{cvprblue!4}6 \\
    \bottomrule
  \end{tabular}
  \caption{\textbf{The scales each task chooses.} \method adapts the scale of its point queries to each task, each target choosing among the point, disks of 20, 80, and 320\,km, and their average (Section~\ref{sec:queries}). Each row gives how often (\%) a kind of CoordBench task chooses each scale, with darker cells chosen more often (Section~\ref{sec:abl-disks}).}
  \label{tab:scales}
\end{table}

\noindent\textbf{Obtaining a region representation.} Computing a region's embedding (Eq.~\ref{eq:region}) comes down to counting how many cells inside the region belong to each territory. This would scale with the region's area, but two properties make this much faster. First, HEALPix numbers its cells sequentially along horizontal rows of constant latitude. As a result, we can quickly find the cell IDs inside a region by locating where the region's boundary enters and exits each HEALPix row, similar to scanline polygon filling~\cite{foley1990graphics}. Second, \method stores its territory-to-cell mapping as consecutive cell ID intervals along each row (e.g., cells 150--260 belong to territory $t$). Finding each territory's overlap with the region therefore involves simply intersecting two sorted lists of intervals: if the region spans cells 100--180 on that row, its overlap with territory $t$ is immediately 150--180 (31 cells). Query cost thus scales with the boundary and the number of territory intervals encountered ($\tilde{O}(E+Q+J)$ for an outline with $E$ edges, $Q$ row crossings, and $J$ overlapping territory intervals). 

\noindent\textbf{Error at the outline.} A cell that falls on the outline can lie partly outside the region. \method follows a simple and quick rule: a cell counts as inside the region if its center is inside, and as outside otherwise. This rule needs only the points where the outline crosses each row, which the query has computed anyway to find the region's intervals. A more accurate estimate would count each cell on the outline by the fraction of its area that falls inside the region. However, as Table~\ref{tab:outline} shows, this barely changes the embeddings: even for the smallest polygons (100--1{,}000\,km$^2$), which have the most outline for their area, a polygon's embedding changes on average by 0.1\% of the variance across polygons, and US-PolyBench's scores by area integration (the plain area average of Eq.~\ref{eq:region}, without land types) change by $+$0.003 for them and $+$0.001 over all polygons.

\section{Ablations}
\label{sec:suppl-ablations}
\begin{table*}[t]
  \centering
  \footnotesize
  \setlength{\tabcolsep}{6pt}
  \begin{tabular}{@{}llrrrrrr@{}}
    \toprule
    & & & \multicolumn{2}{c}{Polygons} & \multicolumn{3}{c}{Scored test} \\
    \cmidrule(lr){4-5} \cmidrule(l){6-8}
    Task & Unions of & Targets & Train & Test & Mean & Spread & Percentiles \\
    \midrule
    Census, health & ZIP codes & 12, 84 & 16{,}000 & 3{,}600 & 3{,}600 & 2{,}112 & 2{,}112 \\
    Housing & ZIP codes & 12 & 16{,}000 & 3{,}600 & 3{,}600 & 2{,}105 & 2{,}105 \\
    Forest maturity, productivity & ZIP codes & 8, 4 & 16{,}000 & 3{,}600 & 2{,}669 & 2{,}425 & 2{,}425 \\
    Slope & ZIP codes & 4 & 16{,}000 & 3{,}600 & 3{,}600 & 3{,}600 & 3{,}600 \\
    Crop yields & Counties & 12 & 5{,}979 & 1{,}190 & 1{,}190 & 578 & 578 \\
    \bottomrule
  \end{tabular}
  \caption{\textbf{US-PolyBench.} We list each task's targets and its polygons in one evaluation (the median over its 30), drawn evenly over the size bands. \emph{Scored test} counts the test polygons a target is scored on, as the spread and percentiles need at least 20 ZIP code areas or counties, or enough forest. Refer to Section~\ref{sec:suppl-polygons} for details.}
  \label{tab:polybench-stats}
\end{table*}

We ablate the following components of \method: weighting the merge by population (Section~\ref{sec:abl-people}), the code width (Section~\ref{sec:abl-width}), the ground layer's handling of sparse photos (Section~\ref{sec:abl-sparse}), reading \method over disks (Section~\ref{sec:abl-disks}), and satellite data cleaning (Section~\ref{sec:abl-cleaning}).

\subsection{Weighting \method's Merging by Population}
\label{sec:abl-people}
As noted in Section~\ref{sec:representation}, \method's merge can be steered toward what a practitioner cares about. By default, \method treats each chip equally when allocating territories wherever the landscape varies most. However, for tasks focused on people, such as income or health, a practitioner may instead prefer finer resolution in cities and towns at the expense of sparser representation in rural areas. To achieve this, we assign each chip $i$ a weight $\rho_i = (1 - \alpha) + \alpha\,p_i/\bar{p}$, where $p_i$ is its local population from WorldPop~\cite{worldpop2018}, $\bar{p}$ is the mean population across all chips (normalizing the weights to mean 1), and $\alpha \in [0, 1]$ controls the population emphasis ($\alpha = 0$ recovers unweighted \method). Increasing $\alpha$ makes merging populated chips more costly, shifting territories from rural regions into cities at a fixed total territory budget.

Figure~\ref{fig:people}a illustrates this redistribution at a fixed territory count. As $\alpha$ grows, territories become finer where people concentrate and coarser elsewhere. For example, at $\alpha = 0.75$, Paris expands from 26 to 200 territories, while the Mongolian steppe region shrinks from 28 to 9. Figure~\ref{fig:people}b shows the corresponding trade-off on CoordBench: human-centered tasks improve while land-focused tasks dip slightly. As a result, socioeconomic $R^2$ rises by up to 0.028, whereas environmental $R^2$ drops by 0.004 and land-cover accuracy falls by 0.3 points.

\subsection{Varying the Code Width}
\label{sec:abl-width}
Each territory in \method stores a compact satellite code $z_t\in\mathbb{R}^k$, set to $k=64$ by default (Sections~\ref{sec:representation} and~\ref{sec:setup}). Larger $k$ captures finer detail within each territory, but increases model size linearly. To isolate this trade-off, Figure~\ref{fig:width} varies $k$ from 4 to 128 while keeping the total number of territories fixed.

Wider codes generally improve held-out chip reconstruction ($R^2$ rises from 0.507 at $k=4$ to 0.600 at $k=128$), but downstream performance quickly saturates. Performance degrades sharply below $k=16$, falling by up to 0.08\,$R^2$ on polygons at $k=4$, then climbs modestly through $k=64$ (by at most 0.008\,$R^2$ from $k=16$ to 64). Doubling the width to $k=128$ adds 86\,MB (231\,MB vs.\ 145\,MB) for negligible gain: only $+0.001$\,$R^2$ on points and adaptive polygon queries, and $+0.007$\,$R^2$ under area integration. We therefore choose $k=64$ as a strong balance of accuracy and size.

\subsection{Handling Sparse Photos}
\label{sec:abl-sparse}
In Section~\ref{sec:modalities}, the ground layer adds ground-level photos to each territory through a residual code (Eq.~\ref{eq:layer}). Because photos cluster in cities, however, many territories contain only a handful of photos---or none at all---so a territory-specific residual can easily overfit. We therefore decompose the photo residual into two levels: a regional residual $r_{g(t)}$ for the surrounding parent HEALPix cell $g(t)$ (roughly 100\,km across) and a local residual $r_t$ for the territory itself:
\begin{equation}
  D(t) = H\big([z_t;\; r_{g(t)} + r_t]\big).
  \label{eq:sparse-layer}
\end{equation}

Both residuals are regularized toward zero with an $L_2$ penalty of strength $\gamma=16$. Consequently, a territory with $n_t$ photos retains roughly $n_t/(n_t+\gamma)$ of its local residual (e.g., 91\% with 160 photos, but only 11\% with 2). Its parent cell pools all $N_g$ photos across its territories and retains roughly $N_g/(N_g+\gamma)$ of the regional residual. Because $N_g$ is typically much larger than $n_t$, a sparse territory with 2 photos inside a parent cell of 500 photos still inherits 97\% of a well-estimated regional residual. Only where the surrounding cell is sparse as well does the prediction fall back cleanly to the satellite code $z_t$.

Table~\ref{tab:sparsity} confirms the benefit: removing the parent-cell residual and shrinkage drops \method's CoordBench performance from 0.463 to 0.446\,$R^2$ and from 64.3\% to 64.0\% accuracy.

\begin{table*}[t]
  \centering
  \footnotesize
  \setlength{\tabcolsep}{2.1pt}
  \resizebox{\textwidth}{!}{%
  \begin{tabular}{@{}l@{\hspace{4pt}}lccccc>{\hspace{2pt}}ccccc>{\hspace{2pt}}ccccc@{}}
    \toprule
    &  & \multicolumn{5}{c}{Socioeconomic (26), $R^2$} & \multicolumn{5}{c}{Environmental (10), $R^2$} & \multicolumn{5}{c}{Land cover (16), accuracy (\%)} \\
    \cmidrule(r{6pt}){3-7} \cmidrule(r{6pt}){8-12} \cmidrule{13-17}
    Method & Data & Rand. & 2$^\circ$ & 10$^\circ$ & 20$^\circ$ & 40$^\circ$
           & Rand. & 2$^\circ$ & 10$^\circ$ & 20$^\circ$ & 40$^\circ$
           & Rand. & 2$^\circ$ & 10$^\circ$ & 20$^\circ$ & 40$^\circ$ \\
    \midrule
    Coord.\ IDW & \dnone\dnone\dnone\dnone & \textbf{0.616} & 0.311 & 0.037 & $-$0.036 & $-$0.170 & 0.827 & 0.756 & 0.575 & 0.416 & 0.238 & 67.7 & 62.8 & 55.7 & 53.0 & 51.2 \\
    Cartesian 3D & \dnone\dnone\dnone\dnone & 0.113 & 0.050 & $-$0.119 & $-$0.194 & $-$0.449 & 0.200 & 0.189 & $-$0.008 & $-$0.120 & $-$0.360 & 51.8 & 50.6 & 46.4 & 45.8 & 44.4 \\
    Wrap (sin/cos) & \dnone\dnone\dnone\dnone & 0.137 & 0.073 & $-$0.100 & $-$0.190 & $-$0.452 & 0.379 & 0.368 & 0.170 & 0.069 & $-$0.076 & 53.1 & 52.2 & 48.3 & 46.8 & 45.2 \\
    \midrule
    SINR~\cite{sinr2023} & \dnone\dnone\dnone\dbird & 0.434 & 0.269 & $-$0.069 & $-$0.153 & $-$0.353 & 0.750 & 0.721 & 0.500 & 0.204 & 0.145 & 63.8 & 61.4 & 55.2 & 51.4 & 49.5 \\
    SatCLIP~\cite{satclip2025} & \dsat\dnone\dnone\dnone & 0.432 & 0.265 & 0.006 & $-$0.032 & $-$0.258 & 0.691 & 0.661 & 0.534 & 0.458 & 0.358 & 63.8 & 60.8 & 55.0 & 52.4 & 51.9 \\
    Climplicit~\cite{climplicit2025} & \dnone\dnone\dclim\dnone & 0.508 & 0.303 & 0.013 & $-$0.050 & $-$0.320 & 0.802 & 0.776 & 0.651 & 0.547 & 0.499 & 66.7 & 63.2 & 57.1 & 54.6 & 52.8 \\
    GeoCLIP~\cite{geoclip2023} & \dnone\dphoto\dnone\dnone & 0.480 & 0.378 & 0.200 & 0.203 & 0.038 & 0.706 & 0.684 & 0.572 & 0.496 & 0.433 & 63.5 & 60.6 & 56.0 & 54.6 & 54.2 \\
    CSP-iNat~\cite{csp2023} & \dnone\dphoto\dnone\dnone & 0.325 & 0.208 & $-$0.034 & $-$0.183 & $-$0.453 & 0.698 & 0.680 & 0.420 & 0.263 & 0.047 & 61.4 & 59.4 & 54.0 & 51.3 & 48.2 \\
    CSP-fMoW~\cite{csp2023} & \dsat\dnone\dnone\dnone & 0.310 & 0.203 & $-$0.037 & $-$0.153 & $-$0.418 & 0.658 & 0.677 & 0.460 & 0.317 & 0.079 & 61.7 & 60.0 & 54.8 & 51.9 & 47.7 \\
    GAIR~\cite{gair2026} & \dsat\dphoto\dnone\dnone & 0.377 & 0.178 & $-$0.176 & $-$0.187 & $-$0.428 & 0.559 & 0.523 & 0.260 & 0.152 & $-$0.057 & 60.3 & 57.1 & 51.7 & 49.6 & 48.5 \\
    TTE~\cite{tte2026} & \dsat\dnone\dnone\dnone & 0.474 & 0.286 & 0.063 & $-$0.024 & $-$0.233 & 0.796 & 0.769 & 0.682 & 0.599 & 0.535 & 66.2 & 62.5 & 58.2 & 55.8 & 54.7 \\
    TaxaBind~\cite{taxabind2025} & \dsat\dphoto\dclim\dnone & 0.433 & 0.291 & 0.108 & 0.090 & $-$0.112 & 0.717 & 0.694 & 0.584 & 0.508 & 0.466 & 63.9 & 61.0 & 55.9 & 54.4 & 53.7 \\
    SLED~\cite{sled2026} & \dsat\dnone\dnone\dnone & 0.496 & 0.268 & $-$0.024 & $-$0.113 & $-$0.405 & 0.714 & 0.653 & 0.268 & $-$0.062 & $-$0.366 & 66.0 & 62.0 & 53.9 & 49.9 & 46.0 \\
    \midrule
    MIND+CP~\cite{mind2026} & \dsat\dphoto\dclim\dbird & 0.572 & 0.397 & 0.207 & 0.165 & 0.003 & 0.827 & 0.798 & 0.746 & 0.692 & 0.638 & 67.8 & 64.6 & 59.9 & 57.8 & 56.3 \\
    \midrule
    \rowcolor{cvprblue!6}\multicolumn{17}{@{}l}{\textbf{\method (ours)}} \\
    \rowcolor{cvprblue!6}\quad Satellite, at the point & \dsat\dnone\dnone\dnone & 0.477 & 0.382 & 0.193 & 0.180 & 0.015 & 0.769 & 0.759 & 0.676 & 0.610 & 0.584 & 65.6 & 63.9 & 61.0 & 59.4 & 58.4 \\
    \rowcolor{cvprblue!6}\quad + adaptive-scale queries & \dsat\dnone\dnone\dnone & 0.537 & 0.423 & 0.200 & 0.173 & 0.020 & 0.824 & 0.813 & 0.743 & 0.673 & 0.631 & 68.4 & 66.3 & 63.2 & 61.2 & 59.6 \\
    \rowcolor{cvprblue!6}\quad + ground photos & \dsat\dphoto\dnone\dnone & 0.569 & 0.458 & 0.266 & 0.265 & 0.098 & 0.833 & 0.821 & 0.766 & 0.711 & 0.664 & \textbf{69.0} & \textbf{66.8} & 63.7 & \textbf{61.9} & 59.8 \\
    \rowcolor{cvprblue!14}\quad + climate & \dsat\dphoto\dclim\dnone & 0.571 & \textbf{0.460} & \textbf{0.269} & \textbf{0.270} & \textbf{0.109} & \textbf{0.848} & \textbf{0.839} & \textbf{0.799} & \textbf{0.746} & \textbf{0.702} & \textbf{69.0} & \textbf{66.8} & \textbf{63.9} & \textbf{61.9} & \textbf{60.0} \\
    \bottomrule
  \end{tabular}}
  \caption{\textbf{CoordBench Performance, every location encoder.} MIND's 52 benchmarks~\cite{mind2026} by category (number of datasets) spanning a diverse set of queries about the Earth, with every location encoder MIND evaluates (Table~\ref{tab:coordbench} shows a subset) and its published results; the best in each column in bold. \datakey}
  \label{tab:coordbench-full}
\end{table*}

\begin{table}[t]
  \centering
  \small
  \begin{tabular}{@{}lcccc@{}}
    \toprule
    & \multicolumn{2}{c}{$R^2$} & \multicolumn{2}{c}{Accuracy (\%)} \\
    \cmidrule(lr){2-3} \cmidrule(l){4-5}
    Encoder & Point & Disks & Point & Disks \\
    \midrule
    SatCLIP~\cite{satclip2025} & 0.212 & 0.230 & 56.8 & 57.8 \\
    TTE~\cite{tte2026} & 0.272 & 0.272 & 59.5 & 59.5 \\
    MIND-3072~\cite{mind2026} & 0.329 & 0.333 & 60.4 & 60.4 \\
    \bottomrule
  \end{tabular}
  \caption{\textbf{Baselines read over disks.} Each baseline at the point and over disks of 20, 80, and 320\,km, each target choosing its scale as for \method; means over the five splits. Disks help SatCLIP and barely change TTE and MIND-3072.}
  \label{tab:baseline-disks}
\end{table}

\subsection{Reading \method over Disks}
\label{sec:abl-disks}
In Section~\ref{sec:queries}, we discuss how \method reads each point at the point itself and over disks of 20, 80, and 320\,km around it, each task choosing among these scales and their average on its training data. This pays off: for example, reading the satellite layer over disks improves environmental tasks by up to 0.07\,$R^2$ (Table~\ref{tab:coordbench}). Here we look at which scales the tasks choose.

Table~\ref{tab:scales} shows that the choice of scale follows what each task cares about. Tasks that vary over broad areas choose wide disks: regions and biomes the 320\,km disk (62\% of the time), and climate the 80\,km disk (45\%). Tasks about what is on the ground at the place itself choose the point: land cover and use (83\%), vegetation (74\%), and population and infrastructure (67\%). Health, living conditions, and soil and terrain mostly choose the average of all scales (55--67\%), which combines a place's own detail with its surroundings.

\subsection{Cleaning the Satellite Chips}
\label{sec:abl-cleaning}

Each Major TOM cell comes from a single Sentinel-2 image captured on one date. Neighboring chips from different Sentinel images can therefore differ due to season, lighting, or haze. Left uncorrected, these shifts create artificial seams at image boundaries that Stage~1 would mistake for territory borders.

Before fitting, we remove these image-specific offsets in two steps. First, we identify the low-rank subspace of acquisition variation (top 32 directions) via eigendecomposition: comparing nearby chip pairs from the same image against pairs at the same distance from different images isolates the covariance of image-to-image shifts from true landscape change. Second, for each image, we compare its mean embedding to its neighboring images, project that difference onto the acquisition subspace, and shrink it toward zero so real differences in the land are preserved. Subtracting the resulting offset removes the acquisition date seams. Our retrained MIND baseline (Section~\ref{sec:capabilities}) is trained on the same cleaned chips.

Without cleaning, refitting the satellite layer to the same size costs \method 0.013\,$R^2$ (0.389 vs.\ 0.402) and 0.7 points of accuracy on CoordBench, and 0.013\,$R^2$ on average across the seven US-PolyBench tasks.

\setcounter{topnumber}{99}  
\section{Polygon Tasks}
\label{sec:suppl-polygons}

This section details US-PolyBench, our benchmark for regional polygon queries (Section~\ref{sec:setup}), along with our adaptive integration and analyses. Below, we describe how polygons, targets, and spatial splits are constructed, how point encoders and \method are probed, and how adaptive integration behaves across land-type counts, baselines, and tasks.

\noindent\textbf{Polygons.} Each US-PolyBench polygon is a connected union of contiguous U.S.\ ZIP code areas (or counties for crop yields). Across three random draws, we grow polygons spanning four area bands: 100 to 1{,}000, 1{,}000 to 10{,}000, 10{,}000 to 100{,}000, and above 100{,}000\,km$^2$ (county unions begin near 1{,}000\,km$^2$). A polygon is included in a given task only when the task's underlying labels cover nearly all of its area.

\noindent\textbf{Targets.} Each target is the mean, spread, or 10th or 90th percentile of a variable over a part of the polygon. Each task's variables and their sources:
\begin{itemize}
  \item \textbf{Census:} income, home value, and population density (PDFM~\cite{pdfm2024}), over the polygon's residents (12 targets).
  \item \textbf{Health:} 21 health rates (PDFM~\cite{pdfm2024}), over the polygon's residents (84 targets).
  \item \textbf{Housing:} the shares of homes that are single-family detached, built before 1960, and built in 2000 or later (American Community Survey 2018--2022~\cite{acs2023}), over the polygon's homes (12 targets).
  \item \textbf{Forest maturity:} live basal area per forested acre and stand age, from USDA Forest Inventory and Analysis field plots~\cite{fia2026} measured in 2012--2021, over the polygon's forest.
  \item \textbf{Forest productivity:} site productivity, the wood a forest can grow per acre and year, in seven classes, from the same plots~\cite{fia2026}.
  \item \textbf{Slope:} from the Copernicus GLO-30 elevation model~\cite{copernicusdem2022}, over the polygon's cropland in the 2021 Cropland Data Layer~\cite{cdl2011}.
  \item \textbf{Crop yields:} corn, soybean, and winter wheat yields per harvested acre, from the 2017 and 2022 Censuses of Agriculture~\cite{nass2024census}, over the polygon's harvested acres, each crop scored where it covers at least 1\% of the polygon's land.
\end{itemize}

Most labels are measured per ZIP code, county, or forest plot, so a small polygon covering just a few areas has enough data for a mean, but too few measurements for a reliable spread or percentile. We therefore evaluate spread and percentile targets only on polygons with at least 20 areas or plots, whereas means are scored on most polygons and slope (measured on 30\,m pixels) is scored on every polygon (Table~\ref{tab:polybench-stats}).

\noindent\textbf{Splits and scoring.} For each block size (10$^\circ$ and 20$^\circ$), the blocks are dealt into five folds, each holding 15--25\% of the land. Training and test polygons are drawn evenly over polygon area within each band, so that both have the same sizes. Each task thus has 30 evaluations (three draws, two block sizes, and five folds), whose polygons Table~\ref{tab:polybench-stats} gives. $R^2$ is floored at $-1$ per target, averaged over a task's targets, and then over its 30 evaluations.

\noindent\textbf{Probing.} A point encoder describes a polygon by the embeddings of random points inside it, summarized as their mean and standard deviation, the 10th, 25th, 50th, 75th, and 90th percentiles of their top 16 principal components, and the polygon's log area. Each encoder is given enough sampled points for this summary to stabilize (Section~\ref{sec:setup}). To choose that number, we draw two independent point samples in each of 4{,}000 polygons and pick the smallest sample size at which the two summaries differ by less than 1\% of the variance across polygons in every size band. A ridge regression then predicts the targets from the summary, with its penalty chosen on the training polygons alone. 

\noindent\textbf{Adaptive integration.} Section~\ref{sec:integration} gives each land type $j$ a weight $w_j$, which each task learns from its training labels in three steps. First, a territory whose code lies between two land types should not take only one's weight, so it takes a blend, $w_t=\sum_j \pi_{tj}\, w_j$, with memberships $\pi_{tj}$ given by a softmax of minus its squared distances to the 32 nearest land-type centers.  Second, writing $w_j=e^{\theta_j}$ so that the weights stay positive, we start from $\theta=0$, which is area integration, and adjust $\theta$ to minimize the leave-one-out error of a ridge regression on 5{,}000 training polygons. Finally, the polygons are pooled once under the learned weights and probed by ridge regression, as with area integration. A variable's statistics (its mean, spread, and percentiles) share one set of weights.

\begin{figure}[t]
  \centering
  \includegraphics[width=0.7\linewidth]{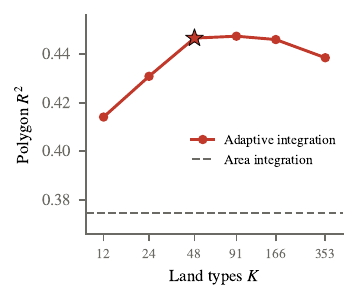}
  \caption{\textbf{Number of land types.} We vary the number of land types $K$ that adaptive integration weighs, with \method's territories fixed, and score it by its mean $R^2$ over US-PolyBench's seven tasks, against area integration without land types (dashed); \method ($K=48$) is the star. Refer to Section~\ref{sec:suppl-polygons} for details.}
  \label{fig:ktypes}
\end{figure}

\begin{table}[t]
  \centering
  \footnotesize
  \setlength{\tabcolsep}{3pt}
  \begin{tabular}{@{}lcccc@{}}
    \toprule
    & \multicolumn{2}{c}{Socioeconomic} & \multicolumn{2}{c}{Environmental} \\
    \cmidrule(r){2-3} \cmidrule(l){4-5}
    Method & 10$^\circ$ & 20$^\circ$ & 10$^\circ$ & 20$^\circ$ \\
    \midrule
    MIND (k-means) & $+$0.010 & $+$0.008 & $+$0.026 & $+$0.030 \\
    \method & $\mathbf{+0.099}$ & $\mathbf{+0.090}$ & $\mathbf{+0.056}$ & $\mathbf{+0.055}$ \\
    \bottomrule
  \end{tabular}
  \caption{\textbf{Adaptive integration for MIND.} The gain in $R^2$ from adaptive integration over area integration on US-PolyBench (grouped and held out as in Table~\ref{tab:polygons}), comparing our retrained MIND baseline (with 48 k-means land types on its satellite embeddings and soft memberships as in \method) against \method with its own land types.}
  \label{tab:inr-types}
\end{table}

\begin{figure}[t]
  \centering
  \includegraphics[width=\linewidth]{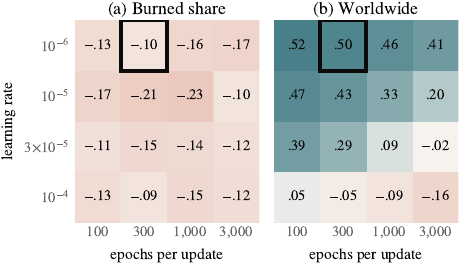}
  \caption{\textbf{MIND's update settings.} Sweep of fine-tuning settings for our retrained MIND baseline across four learning rates (rows) and four epoch counts per fire update (columns), scored after all 13 fire updates on (a) burned share (balanced $R^2$, each fire held out) and (b) global retention ($R^2$ on held-out chips, 0.53 before updates); teal is better, orange is worse. The black box marks the setting used in the main text ($10^{-6}$, 300 epochs), which balances learning the fires against retaining the global fit.}
  \label{fig:update-grid}
\end{figure}
\begin{figure*}[t]
  \centering
  \includegraphics[width=\linewidth]{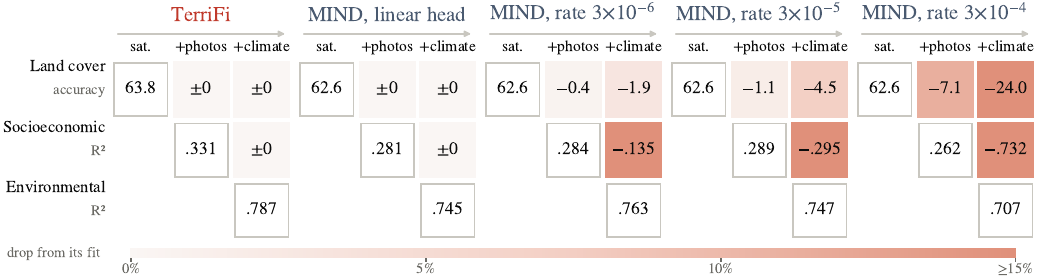}
  \caption{\textbf{New modalities without drift.} We add ground photos and then climate (left to right in each panel) to \method and to MIND, the implicit encoder trained on our data (Section~\ref{sec:capabilities}), and track frozen CoordBench predictors built on earlier modalities. For MIND, we show both a frozen backbone with linear heads for each new modality and full-network fine-tuning for one epoch per new modality across three peak learning rates (the main text reports $3{\times}10^{-6}$).}
  \label{fig:drift-rates}
\end{figure*}

\noindent\textbf{Ablating the number of land types $K$.} Adaptive integration groups \method's territories into $K=48$ land types (Section~\ref{sec:integration}). Choosing $K$ balances resolution against generalization. With too few land types, distinct landscapes that a task needs to weight differently (such as towns and surrounding farmland) get lumped together. With too many, individual land types appear in fewer training polygons, making their weights noisier and prone to overfitting. Figure~\ref{fig:ktypes} tests this trade-off by varying $K$ from 12 to 353 while keeping the underlying territories fixed. Mean US-PolyBench $R^2$ rises from 0.414 at $K=12$ to 0.447 at $K=48$, plateaus through $K=166$, and drops to 0.439 at $K=353$. Performance is therefore strongest between roughly 50 and 170 land types, and we pick $K=48$ as the most compact choice in that range.

\noindent\textbf{Adaptive integration for MIND.} Implicit point encoders do not naturally support adaptive integration: they lack discrete land types and represent a polygon only through sampled points. \method's territories, by contrast, provide both exact area fractions and land types clustered from their codes. For a fair comparison, we construct 48 land types for MIND (our retrained implicit encoder, Section~\ref{sec:capabilities}) via k-means on its satellite embeddings, assign each of a polygon's 1{,}024 sampled points soft memberships in those clusters, and learn the land-type weights with the same objective as \method. As Table~\ref{tab:inr-types} shows, this yields only modest gains for MIND ($+0.008$ to $+0.030$\,$R^2$), compared with $+0.055$ to $+0.099$\,$R^2$ for \method. The gap is widest on socioeconomic tasks, where MIND improves least ($+0.008$ to $+0.010$ vs.\ $+0.090$ to $+0.099$). We attribute this to MIND's smooth representation (Figure~\ref{fig:representations}): small towns blur into surrounding farmland, so k-means clusters mix the two, whereas \method's territories preserve sharp boundaries that keep distinct land types cleanly separated.

\noindent\textbf{What adaptive integration weighs.} Each US-PolyBench target is aggregated over the specific part of a polygon that the statistic concerns. In a polygon spanning both a city and surrounding farmland, census income reflects the city's residents (even if the city occupies only a small fraction of the area). Crop yields, on the other hand, reflect only the farmland. Adaptive integration recovers this task-specific focus only from the training labels, without any supervision on which land types matter. Figure~\ref{fig:attention} shows this around Denver, a region combining urban areas, plains farmland, and forested mountains. Across five tasks, the top row maps the learned territory weights and the bottom row shows the ground-truth support over which each task's labels are aggregated: population for census and health, tree canopy for forest maturity, cropland for slope, and harvested area for crop yields. The learned weights closely track these ground-truth distributions, with census and health weighting urban territories up to 10 times the regional average, forest maturity focusing on the forested mountains, and slope and crop yields concentrating on the farmland.

\section{CoordBench}
\label{sec:suppl-points}

\noindent\textbf{All location encoders.} Table~\ref{tab:coordbench-full} extends Table~\ref{tab:coordbench} to every location encoder evaluated by MIND~\cite{mind2026}, with its published scores.

\noindent\textbf{Baselines over disks.} \method is read at the point or over disks of 20, 80, and 320\,km, the scale chosen per target on the training folds (Section~\ref{sec:queries}). Table~\ref{tab:baseline-disks} gives the baselines the same choice. Disks add about 0.02\,$R^2$ and one point of accuracy to SatCLIP and almost nothing to TTE or MIND-3072, whose representations are already smooth (Figure~\ref{fig:representations}), so we report the baselines at the point, as published.


\begin{figure*}[t]
  \centering
  \includegraphics[width=\linewidth]{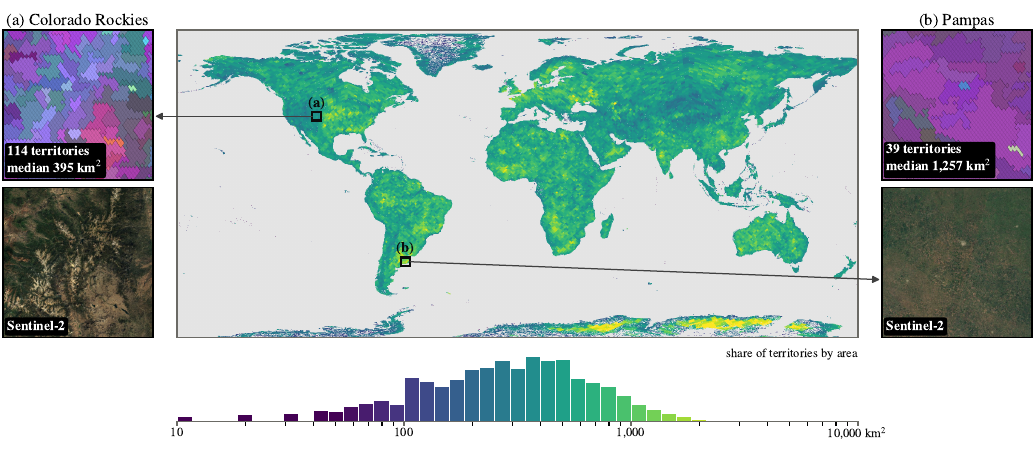}
  \caption{\textbf{Global distribution of territory sizes.} Center: each land cell colored by the median area of \method's territories within its surrounding $\sim$110\,km HEALPix order-6 cell. Territories grow large over homogeneous regions (farmland plains, arid interiors, and the Antarctic ice sheet) and stay small in mountains, along coastlines, and on islands. Bottom: distribution of territory areas using the same color scale. Sides: two 160\,km windows showing \method's territories (false color with darkened borders, top) above Sentinel-2 imagery (bottom). (a) The rugged Colorado Rockies, where forest, rock, snow, and valleys alternate, require 114 territories (median 395\,km$^2$). (b) The uniform farmland of the Pampas requires only 39 (median 1{,}257\,km$^2$).}
  \label{fig:territory-sizes}
\end{figure*}

\section{MIND Implicit Encoder Baseline}
\label{sec:suppl-implicit}
In Section~\ref{sec:capabilities}, we compare \method against MIND~\cite{mind2026} retrained on the same data and at the same size, separating architectural advantages from data differences. Here we detail its architecture and training. We use MIND's residual SIREN~\cite{mind2026,siren2020} at width 1{,}656 (142\,MB, about \method's size), mapping each coordinate to the same three sources as \method (satellite, ground, and climate). We follow MIND's original training recipe: AdamW with weight decay 0.05, batches of 2{,}048, a linear warmup over 1{,}000 steps followed by cosine decay to zero, and cosine plus squared error on the standardized targets. We adjust two hyperparameters for our larger dataset. Whereas the original MIND trains for about two epochs, held-out reconstruction on our satellite chips keeps improving up to 200 epochs (0.48\,$R^2$ after 2 epochs, 0.53 after 200, and only $+$0.001 more at 300), so we train for 200 epochs. We also lower the peak learning rate from $3{\times}10^{-4}$ to $3{\times}10^{-5}$: at $3{\times}10^{-4}$, held-out chip $R^2$ drops from 0.32 after epoch 1 to 0.13 by epoch 28, whereas at $3{\times}10^{-5}$ it rises steadily. Throughout Sections~\ref{sec:suppl-updates} and~\ref{sec:suppl-modalities}, we refer to this retrained 142\,MB model simply as MIND.

\section{Local Updates}
\label{sec:suppl-updates}

In Section~\ref{sec:exp-updates}, we update \method and MIND (retrained on \method's data; Section~\ref{sec:suppl-implicit}) with new Sentinel-2 imagery of 13 wildfires in northwestern Canada, one fire after another, and find that \method learns each fire while MIND does not. Here, we give the details of how MIND is updated. It takes in each fire by fine-tuning on the fire's new chips alone, with its own training recipe (Section~\ref{sec:suppl-implicit}) at a constant learning rate within each update. Figure~\ref{fig:update-grid} compares 16 settings: four learning rates from $10^{-6}$ to $10^{-4}$, and 100 to 3{,}000 epochs per update. None learns the fires: after all 13 updates, the burned share's $R^2$ stays between $-$0.23 and $-$0.09, while longer or faster updates cost more of MIND's fit worldwide (down to $-$0.16 $R^2$ on held-out chips, from 0.53). The main text uses the gentlest rate, $10^{-6}$, with the number of epochs that reads the fires best, 300, which keeps most of the fit worldwide (0.50).

\section{Adding Modalities}
\label{sec:suppl-modalities}

In Section~\ref{sec:exp-modalities}, we sequentially add ground photos and climate to \method and to MIND (retrained on \method's data; Section~\ref{sec:suppl-implicit}), starting from each model's satellite layer alone. While \method's earlier predictors remain unchanged, MIND's drift. Here we detail how MIND incorporates each new modality and evaluate its drift across learning rates. For each added modality, MIND first fits a linear head on top of the frozen backbone, then fine-tunes the entire network for one epoch over the new modality's training data (2.6M training photos, then 202M climate pixels) using its standard recipe (Section~\ref{sec:suppl-implicit}). We also evaluate keeping the backbone frozen with only the linear heads trained.

\begin{table*}[t]
  \centering
  \footnotesize
  \setlength{\tabcolsep}{8pt}
  \begin{tabular}{@{}lccccc@{}}
    \toprule
    & \multicolumn{3}{c}{CoordBench} & US-PolyBench & Overall \\
    \cmidrule(r){2-4} \cmidrule(lr){5-5} \cmidrule(l){6-6}
    Model (size) & Socio. & Env. & Land (\%) & Mean & Mean \\
    \midrule
    \method (145\,MB) & 0.336 & 0.787 & 64.3 & 0.459 & 0.556 \\
    + people weight $\alpha{=}0.9$ (151\,MB) & 0.369 & 0.779 & 63.9 & 0.458 & 0.561 \\
    + 985k territories (383\,MB) & 0.366 & 0.785 & 64.6 & 0.455 & 0.563 \\
    + OSV-5M: \method-Plus (407\,MB) & 0.387 & 0.782 & 64.4 & 0.461 & 0.569 \\
    \bottomrule
  \end{tabular}
  \caption{\textbf{Scaling up \method.} Each row adds one upgrade: population-weighted merging ($\alpha=0.9$, Section~\ref{sec:abl-people}), nearly triple the territories (985{,}730), and OpenStreetView-5M street-level photos in the ground layer. CoordBench scores average across the 52 benchmarks and five splits (Table~\ref{tab:coordbench}), US-PolyBench reports mean adaptive-integration $R^2$ across the four columns of Table~\ref{tab:polygons}, and Overall averages all four scores (with land-cover accuracy as a fraction).}
  \label{tab:scaling}
\end{table*}

Figure~\ref{fig:drift-rates} reports CoordBench scores across all stages and reveals a clear trade-off for MIND. Freezing the backbone prevents drift entirely, but limits how well MIND learns the new modalities: socioeconomic $R^2$ reaches only 0.281 and environmental $R^2$ reaches 0.745, compared with \method's 0.331 and 0.787. Fine-tuning the full network improves the new modalities (up to 0.289 socioeconomic and 0.763 environmental $R^2$), but degrades previously trained predictors, with drift worsening rapidly at higher learning rates. At $3{\times}10^{-4}$, adding climate drops land-cover accuracy by 24.0 points and socioeconomic $R^2$ by 0.732. In all regimes, MIND trails \method, which incorporates each new modality without disturbing earlier ones. The main text reports the gentlest fine-tuning rate ($3{\times}10^{-6}$), which is MIND's best overall setting: it drifts the least while achieving MIND's highest environmental $R^2$ (0.763) and nearly its best socioeconomic $R^2$ (0.284 vs.\ 0.289).

\section{\method's Fitting Details}  
\label{sec:suppl-fit}

\noindent\textbf{Training settings.} Stage~2 jointly trains the territory codes and decoder with Adam on the squared chip reconstruction error for 24 epochs, using batches of 65{,}536 chips and learning rates of 0.03 for the codes and 0.001 for the decoder.

\noindent\textbf{Resulting territory sizes.} Figure~\ref{fig:territory-sizes} shows that \method's territories adapt to local landscape variation. Across two equal 160\,km windows, the varied Colorado Rockies are partitioned into 114 territories with a median area of 395\,km$^2$ (a), whereas the uniform farmland of the Pampas requires only 39 territories with a median area of 1{,}257\,km$^2$ (b). This behavior follows from Ward's merge cost (Eq.~\ref{eq:ward}): merging dissimilar chips is expensive, so territories keep merging across visually similar plains and stop where the terrain changes. Globally, \method's 336{,}742 territories have a median area of 284\,km$^2$ (81 to 801\,km$^2$ from the 10th to the 90th percentile; histogram below the map). Territories are largest over uniform expanses such as the Antarctic ice sheet (up to 7{,}925\,km$^2$), the U.S.\ Corn Belt, and the Pampas (up to about 6{,}000\,km$^2$), and smallest in mountains, along coastlines, and on islands, where 0.6\% of territories remain a single cell.

\section{Scaling Up \method}
\label{sec:suppl-scaling}

Socioeconomic prediction is the most challenging category on CoordBench, and many real-world geospatial applications focus on cities, towns, and populated regions. Section~\ref{sec:abl-people} showed that weighting \method's merge by population shifts modeling capacity toward urban areas and improves socioeconomic performance. Here we push this direction further to build \method-Plus (407\,MB vs.\ 145\,MB), a higher-capacity, urban-focused variant released alongside \method. \method-Plus maintains \method's original satellite chips, climate data, and 48 land types and adds three upgrades: population-weighted merging ($\alpha=0.9$), about three times as many territories (985{,}730 vs.\ 336{,}742) so rural regions retain coverage, and street-level photos from OpenStreetView-5M~\cite{osv5m2024} in addition to MP-16~\cite{mp16_2018} in the ground layer.

Table~\ref{tab:scaling} evaluates these additions. Population weighting improves CoordBench socioeconomic $R^2$ from 0.336 to 0.369, while slightly hurting environmental (0.787 to 0.779) and land-cover (64.3\% to 63.9\%) task performance as territories shift toward cities. Tripling the territory count recovers both (0.785 and 64.6\%). Adding OpenStreetView-5M pushes socioeconomic $R^2$ further to 0.387 ($+$0.051 over \method) while keeping environmental, land-cover, and US-PolyBench scores level. Together, \method and \method-Plus show how \method's capacity can be scaled and targeted directly to the regions that practitioners care about (urban settings in this case).

\end{document}